\documentclass[10pt,twocolumn,letterpaper]{article}

\usepackage[pagenumbers]{cvpr} 

\usepackage{multirow}
\usepackage{colortbl}
\usepackage{wrapfig}
\usepackage[most]{tcolorbox}
\usepackage{makecell}
\usepackage{pifont}
\usepackage{algorithm}
\usepackage{algorithmicx}
\usepackage{algpseudocode}
\usepackage{tabularx}
\usepackage{microtype}

\newcommand{\ours}{DriveTLM\xspace}
\newcommand{\rulebased}{Rule-based\xspace}
\newcommand{\agentic}{Agentic\xspace}
\newcommand{\scenetext}{structured scene text\xspace}
\newcommand{\drivebench}{DriveBench\xspace}
\newcommand{\oc}{\cellcolor{green!20}}
\newcommand{\lingoqa}{LingoQA\xspace}

\newcounter{takeawayonly}
\newcommand{\parag}[1]{\vspace{+0.0mm}\noindent\textbf{#1}}
\newcommand{\takeawayonly}[1]{
  \vspace{-0.05cm}
  \refstepcounter{takeawayonly}
  \begin{tcolorbox}[
      colback=robo_blue!5,                       
      colframe=robo_blue!70!black,               
      arc=4pt,                    
      boxsep=5pt,                 
      left=2pt,                  
      right=2pt,                 
      top=4pt,                    
      bottom=4pt,                 
      boxrule=0.8pt,              
      drop shadow=gray!30!white,  
      enhanced jigsaw             
    ]
    \vspace{-0.15cm}
    \parag{\textbf{\textit{Takeaway\,\thetakeawayonly:}}} #1
    \vspace{-0.15cm}
  \end{tcolorbox}
}
\newcommand{\questionbox}[1]{
  \vspace{-0.05cm}
  \begin{tcolorbox}[
      colback=gray!8,
      colframe=gray!60!black,
      arc=4pt, boxsep=5pt, left=2pt, right=2pt, top=4pt, bottom=4pt,
      boxrule=0.8pt,
      drop shadow=gray!30!white,
      enhanced jigsaw
    ]
    \vspace{-0.15cm}
    \parag{\textbf{\textit{Research question:}}} #1
    \vspace{-0.15cm}
  \end{tcolorbox}
}
\newcounter{conclusion}

\renewcommand{\paragraph}[1]{\vspace{1.25mm}\noindent\textbf{#1}}

\definecolor{green}{HTML}{0aa344}
\definecolor{red}{HTML}{c93756}
\definecolor{darkgreen}{HTML}{068C52}
\definecolor{fullgreen}{rgb}{0.502, 0.788, 0.643}
\definecolor{fullred}{rgb}{0.800, 0.447, 0.541}
\definecolor{lightgreen}{RGB}{225, 239, 217}
\definecolor{lightblue}{RGB}{203, 220, 235}
\definecolor{fullgray}{RGB}{219, 223, 234}
\definecolor{fullpurple}{RGB}{205, 193, 255}
\definecolor{darkred}{RGB}{204, 114, 138}
\definecolor{darkpurple}{RGB}{171, 151, 255}
\definecolor{darkgray}{RGB}{114, 114, 114}

\definecolor{teal}{HTML}{14B8A6}
\definecolor{sky}{HTML}{38BDF8}
\definecolor{indigo}{HTML}{6366F1}
\definecolor{navy}{HTML}{1E3A8A}

\definecolor{amber}{HTML}{F59E0B}
\definecolor{coral}{HTML}{FF6B6B}
\definecolor{peach}{HTML}{FFB4A2}

\definecolor{sage}{HTML}{A8C3A1}
\definecolor{dustyblue}{HTML}{9BB4C7}
\definecolor{mauve}{HTML}{BFA6C9}
\definecolor{clay}{HTML}{C9B29B}

\definecolor{robo_blue}{RGB}{66, 133, 244}
\definecolor{robo_red}{RGB}{192, 0, 0}
\definecolor{robo_yellow}{RGB}{251, 189, 5}
\definecolor{robo_green}{RGB}{0, 176, 80}
\definecolor{robo_gray}{RGB}{100, 100, 100}

\definecolor{cvprblue}{rgb}{0.21,0.49,0.74}
\usepackage[pagebackref,breaklinks,colorlinks,allcolors=cvprblue]{hyperref}

\def\confName{CVPR}
\def\confYear{2027}

\title{Fail to See or Fail to Reason? Probing VLMs on Driving VQA with Tool-Derived Scene Text}

\author{%
Jie Zhu$^{1}$\thanks{Work done during an internship at Bosch USA.} \quad
Xingpeng Sun$^{2}$ \quad
Yibo Yang$^{3}$ \quad
Xin Li$^{3}$ \quad
Wenbin He$^{3}$ \quad
Xiaoming Liu$^{1}$ \quad
Liu Ren$^{3}$ \\
$^1$University of North Carolina at Chapel Hill \quad
$^2$Purdue University \quad
$^3$Bosch USA
}

\begin{document}
\maketitle

\begin{abstract}
What limits vision-language models (VLMs) in driving visual question answering (VQA): perceiving scene facts or reasoning with them? Prior studies identify weaker perceptual capabilities in smaller models but focus on individual question types, leaving unexplored how incorrect scene facts affect models of different sizes across diverse driving tasks. We introduce DriveTLM, a training-free probe that replaces the image with structured scene text. Off-the-shelf tools extract objects, road layout, relations, and motion from images or videos, and a deterministic textualizer writes their outputs as the only input to a frozen VLM without any domain fine-tuning. The evidence thus becomes controllable: we can replace estimates with ground truth, edit single facts, change their form and selection, or restore the image. We first show that scene text can replace visual input: on DriveBench, it outperforms direct image input and matched prompting baselines across models from small VLMs to GPT-5.5; on LingoQA it also improves video answering. We then show that the representation of scene facts matters: the same tool outputs help most once measurements are interpreted and facts are selected for the question. With the text format fixed, ground-truth scene facts improve performance across all tasks, with the largest gains in Perception. A stronger answering model primarily benefits Planning. These results suggest that perception remains the primary bottleneck across model sizes, while planning also relies on stronger reasoning capabilities. Finally, combining scene text with images further improves performance, demonstrating their complementarity. 
\end{abstract}

\section{Introduction}

Driving visual question answering (VQA) evaluates a model's ability to identify objects, interpret scene geometry and motion, and determine appropriate actions for the ego vehicle~\cite{qian2024nuscenes,sima2023drivelm,xie2025drivebench,marcu2024lingoqa}. By targeting specific capabilities through questions, driving VQA provides a more fine-grained assessment of scene understanding than aggregate driving metrics. It has therefore become a common evaluation benchmark for vision-language models (VLMs) and vision-language-action models (VLAs)~\cite{fu2024drive,tian2024drivevlm,xu2024drivegpt4}. Recent benchmarks show that VLMs miss small or distant agents, confuse spatial relations, and lean on language priors, producing plausible answers even when the images are degraded or missing~\cite{xie2025drivebench,guo2024drivemllm}. A wrong answer can arise at one of two stages: the model may fail to recover facts from the pixels, or it may fail to use facts it has recovered. Since VLMs perform both stages in a single pass, their answers alone cannot reveal which stage failed, which raises our question:\looseness=-1

\questionbox{What limits VLMs on driving VQA: recovering the facts of a scene, or using them?}

\begin{figure}[t!]
    \centering
    \includegraphics[width=\linewidth]{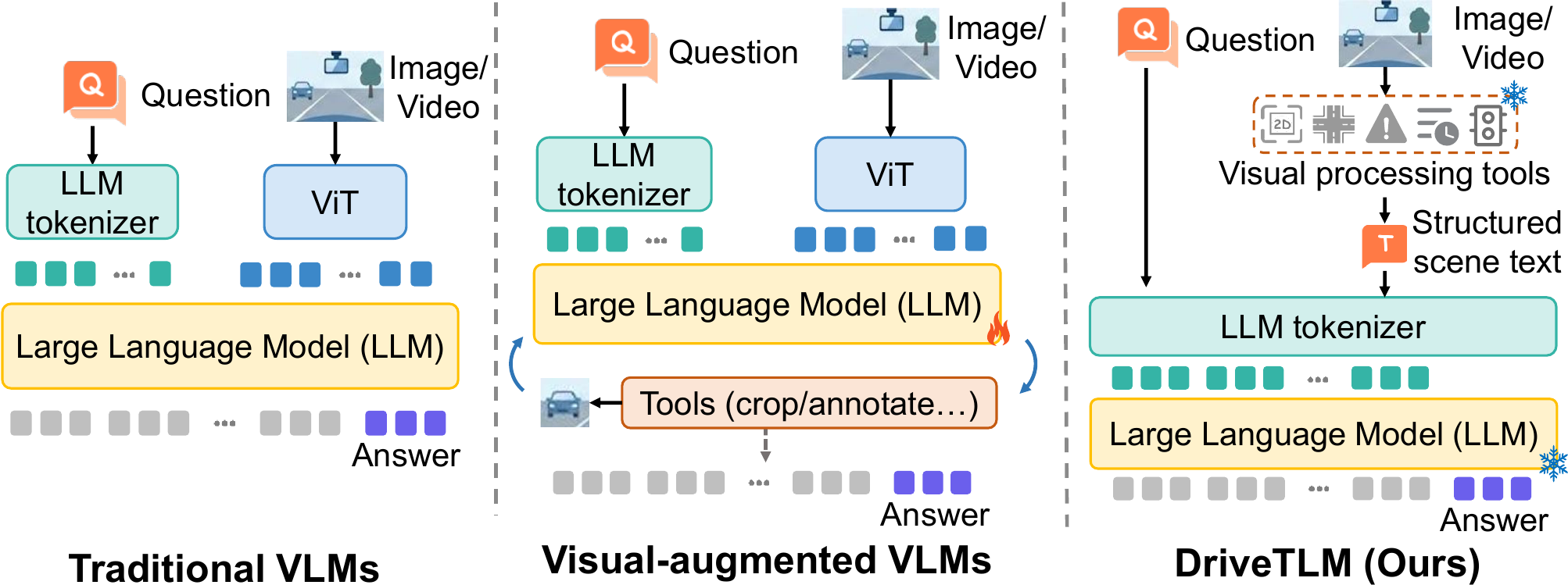}
    \caption{\textbf{How visual information reaches the answering model.}
    \emph{Left:} a traditional VLM extracts visual information and reasons through image or video tokens.
    \emph{Middle:} agents returning crops or annotations retain visual tokens and add intermediate views to the inference context.
    \emph{Right:} \ours delegates visual extraction to processing tools and supplies their outputs as \scenetext; the answering model receives text alone.}
    \label{fig:method_comparison}
    \vspace{-1.5em}
\end{figure}

Telling the two failures apart matters because they call for different remedies: a better perception front end~\cite{ren2015fasterrcnn,huang2026wilddet3d,zhang2026monocop,zhang2026monoia} in one case, a stronger language model in the other. Many approaches improve accuracy without separating them. Fine-tuning on driving data adapts perception and reasoning together~\cite{sima2023drivelm,shao2024lmdrive,li2025recogdrive}; it requires task-specific annotation, ties its gains to the trained backbone, and leaves open which stage improved. Visual and tool prompting, through zoomed crops, region marks, perception programs, or generated scene graphs~\cite{wu2024vstar,hu2024sketchpad,yang2023som,janjua2026p2,mitra2024ccot}, makes the evidence easier to inspect, while the VLM still processes visual tokens and iteratively adds additional visual views at each step. Closer to our question, KLDrive answers better from ground-truth knowledge graphs~\cite{tian2026kldrive}, EgoDyn-Bench traces ego-motion errors to perception~\cite{schafer2026egodyn}, DISSECT finds that scientific VLMs fail to use what they see~\cite{kukreja2026dissect}, and Downscaling Intelligence finds perception weaker in smaller models~\cite{endo2026downscaling}. Each covers one question type or a domain outside driving. Our question concerns the evidence available in practice: can estimates from off-the-shelf camera tools replace a VLM's own reading of the images across driving tasks, what must they contain to be useful, and does perception stay the bottleneck as models grow?\looseness=-1

We study this question with \textbf{\ours}, a training-free probe that makes visual extraction explicit (right of Fig.~\ref{fig:method_comparison}). Its visual processing tools pair off-the-shelf vision models with deterministic geometry rules and cover four kinds of information: objects and signals, roads and environment, relations and risks, and motion over time. A deterministic textualizer writes their outputs as \scenetext, with typed records in which each statement keeps the identifier of the object it describes, for both single images (\textbf{\ours-Frame}) and videos (\textbf{\ours-Video}). The tools either run as a fixed pool (\textbf{\rulebased}) or are chosen by the answering model from their descriptions (\textbf{\agentic}). The answering model, a frozen VLM or a text-only LLM, then receives only this text and the question. This interface lets us hold the model fixed and change the evidence alone: rewrite the same facts in another form, drop the interpretation rules, replace tool estimates with ground truth, edit a single fact, or return the image beside the text. Each such comparison targets one property of the evidence.

These comparisons, on the image benchmark \drivebench and the video benchmark \lingoqa, yield three findings. First, tool-derived scene text alone outperforms direct visual input on \drivebench for answering models from small VLMs to GPT-5.5, lets a 0.6B text-only LLM surpass a 3B VLM that sees the images, and also improves video answering on \lingoqa. Given the same tool outputs, it outperforms matched adaptations of visual and tool prompting methods. Second, the form of the evidence matters: tool outputs help most once measurements are interpreted and facts are selected for the question, whereas visual and tool prompting with the same outputs stays close to raw images. Third, perception remains the primary bottleneck across model sizes. Ground-truth scene facts improve performance across all tasks for answering models from 3B to 38B, whereas increasing model size primarily benefits Planning. Moreover, answers track the queried facts while remaining stable under irrelevant changes to the evidence. Adding the images back still helps, especially on open-ended video questions, so text and pixels are complementary. We make three contributions:
\begin{itemize}[noitemsep, topsep=2pt, leftmargin=1em]
    \item We introduce \ours, a training-free probe that replaces the image with tool-derived \scenetext, turning the evidence a frozen VLM or LLM receives into a variable that can be controlled.
    \item \ours outperforms direct visual input across 15 open answering models and GPT-5.5 and beats matched prompting baselines, so explicit evidence can replace pixels.
    \item Controlled interventions show that tool outputs help most once interpreted and selected for the question, and that perception remains the main bottleneck at every model size, while planning also depends on reasoning.
\end{itemize}

\section{Related Work}

\textbf{Tool-augmented and agentic VLMs.}
External tools extend language models with specialized operations~\cite{schick2023toolformer,qin2024toolllm,shen2023hugginggpt,lu2023chameleon}, while visual programming and multimodal agents compose vision modules or tool outputs for reasoning~\cite{zhu2026fusionagent,gupta2023visprog,suris2023vipergpt,yang2023mmreact,zhu2025qme}. Related methods such as V* and Visual Sketchpad manipulate visual inputs through intermediate visual artifacts~\cite{yang2023som,wu2024vstar,hu2024sketchpad}, and P$^2$ adds tool cues as text beside the image~\cite{janjua2026p2}; VLMs still interpret visual tokens, often with expanded visual context. Driving agents such as AgentThink also call perception tools, yet keep the image input and fine-tune the VLM for tool use~\cite{qian2025agentthink,zheng2026driveagentr1}. \ours instead recasts visual-tool outputs into \scenetext, enabling controlled study of how visual information extraction and representation affect answers.\looseness=-1

\noindent\textbf{VLMs for autonomous driving.}
Driving VLMs combine scene understanding, reasoning, and planning~\cite{tian2024drivevlm,mao2023gpt,nie2024reason2drive,zhang2026vlgdrive}. Many acquire domain competence by fine-tuning on driving data~\cite{marcu2024lingoqa,shao2024lmdrive,li2025recogdrive, mohamud2025hierarchical}, sometimes with reinforcement learning~\cite{jiang2025alphadrive,li2026drive, chahe2025reasondrive}; efficiency-oriented variants shrink the model or compress visual tokens~\cite{gopalkrishnan2024multi,cai2026src}. Other approaches already supply language models with textual descriptions from upstream perception~\cite{mao2023agentdriver,cui2023drivellm,sha2023languagempc,mei2024leapad,tian2026kldrive}, such as the LiDAR and camera BEV map with free-form object captions in Talk2BEV~\cite{choudhary2024talk2bev}, or use object-level representations~\cite{chen2024driving,tian2024token}. Building on this line, \ours contributes a question-conditioned tool-to-text interface for images and videos with typed, attributable records, evaluates it on frozen answering backbones, and uses it for controlled studies that separate extraction, representation, selection, and interpretation.

\noindent\textbf{Driving VQA.}
Driving VQA evaluates specific capabilities through targeted questions. Image benchmarks probe objects, relations, driving decisions, and entity-grounded reasoning~\cite{qian2024nuscenes,sima2023drivelm,guo2024drivemllm,xie2025drivebench,corbiere2026drivingvqa}, while video benchmarks extend to motion, interactions, and spatiotemporal relations~\cite{zeng2025dvbench,kim2025vru,yu2025waymoqa,vo2026drivespatial,ishihara2026strideqa}. Prior studies disentangle perception from reasoning using ground-truth knowledge graphs, kinematics, textual oracles, or smaller models. However, they typically focus on specific question types or non-driving settings~\cite{tian2026kldrive,schafer2026egodyn,kukreja2026dissect,endo2026downscaling,zhu2026refine}. We address this gap by leveraging outputs from off-the-shelf tools to answer diverse driving questions. We further investigate which representation of extracted scene facts best supports zero-shot reasoning in a frozen answering model.
\begin{figure*}[t!]
    \centering
    \includegraphics[width=.9\linewidth]{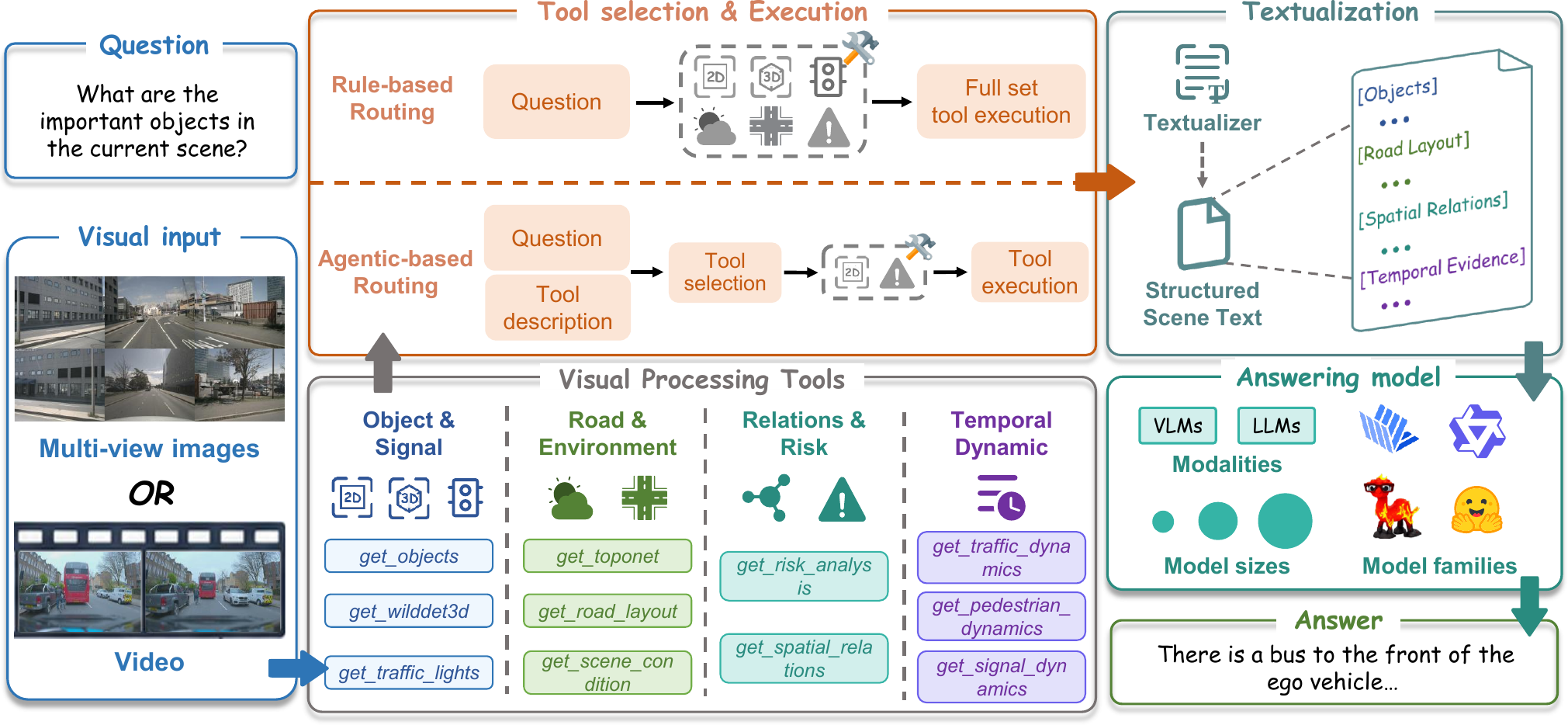}
    \caption{\textbf{Overview of \ours.} Visual processing tools extract information
    from multiview images or videos, covering objects and signals, roads and
    environment, relations and risks, and temporal dynamics. \rulebased routing
    executes the full tool pool; \agentic routing selects tools using the
    question and tool descriptions. A shared textualizer converts tool outputs
    into \scenetext. The answering model uses only this text and the question,
    without visual tokens. This interface supports VLMs and LLMs across model
    sizes and families.}
    \label{fig:overview}
    \vspace{-1em}
\end{figure*}

\section{Methodology}
\label{sec:methods}

\textbf{Definition of \scenetext.}
Structured scene text represents extracted visual information as typed, human-readable records organized by semantic headers such as \texttt{[Objects]}, \texttt{[Road Layout]}, and \texttt{[Video Evidence]}. Each current-frame detection receives a frame-local, camera-scoped identifier (e.g., \texttt{cam\_front\_002}) with its category, camera, normalized 2D box, relative position, lane region, and available depth and heading; associated tool outputs, relations, and risks reuse the same identifier. For video, temporal tools associate detections across adjacent frames and assign clip-local track identifiers (e.g., \texttt{track\_01}), while retaining the current-frame object ID to link trajectories back to \texttt{[Objects]}. These identifiers serve only as internal keys. Low-confidence detections are discarded; unsupported tool fields remain \texttt{unknown}, whereas interpretation sections derive heuristic states from the retained records. Fig.~\ref{fig:scene_text_examples} illustrates the syntax.

\textbf{Formulation.}
Let $V=\{I_t^c\}$ denote a driving observation, where $t$ indexes time and $c$
indexes the available cameras, and let $q$ be a question about that observation.
Given a library of visual processing tools $\mathcal{T}=\{\tau_1,\ldots,\tau_K\}$,
a router $R$ chooses an active tool set $\mathcal{A}_q=R(q,\mathcal{T})\subseteq\mathcal{T}$,
whose tools produce observations
\begin{equation}
    Z_q=\bigl\{\bigl(k,\tau_k(V)\bigr) : \tau_k\in\mathcal{A}_q\bigr\}.
    \label{eq:tools}
\end{equation}
A deterministic textualizer converts $Z_q$ and the question into structured
scene text, concatenating ($\oplus$) its two parts:
\begin{equation}
    s=\underbrace{\Phi_{\mathrm{ev}}(Z_q,q)}_{\text{scene evidence}}
    \oplus\underbrace{\Phi_{\mathrm{int}}(Z_q,q)}_{\text{interpretation}}.
    \label{eq:drivetlm}
\end{equation}
The frozen answering model $M$ receives only $s$ and $q$:
\begin{equation}
    \hat{y}=M(s,q).
    \label{eq:answer}
\end{equation}
Statements in $s$ form five levels: level (i) restates tool outputs, and each higher level is derived from lower ones. $\Phi_{\mathrm{ev}}$ writes the scene evidence, using $q$ only to select sections: (i) tool estimates (e.g., box, depth), (ii) geometric transforms (e.g., depth order), and (iii) semantic relations (e.g., ahead of the ego vehicle). $\Phi_{\mathrm{int}}$ restates this evidence as driving states with fixed rules: (iv) ego-state and risk inferences (e.g., stopping at a red light, potential conflicts) and (v) question-linked statements (e.g., moving-status labels, option matching). Deleting their sections, such as \texttt{[Risk Analysis]}, removes only this interpretation (details in appendix).

\subsection{Overview of \ours}

As illustrated in Fig.~\ref{fig:overview}, \ours consists of four stages: tool selection, tool execution, textualization, and language reasoning. Frame tools process the available camera views, while temporal tools align historical observations and summarize motion and state changes. Current presence, count, and signal color are derived from the latest frame. The resulting \scenetext and question are then passed to the answering model in a single generation call.

\subsection{Visual Processing Tool Design}

\begin{figure}[t!]
    \centering
    \includegraphics[width=\linewidth]{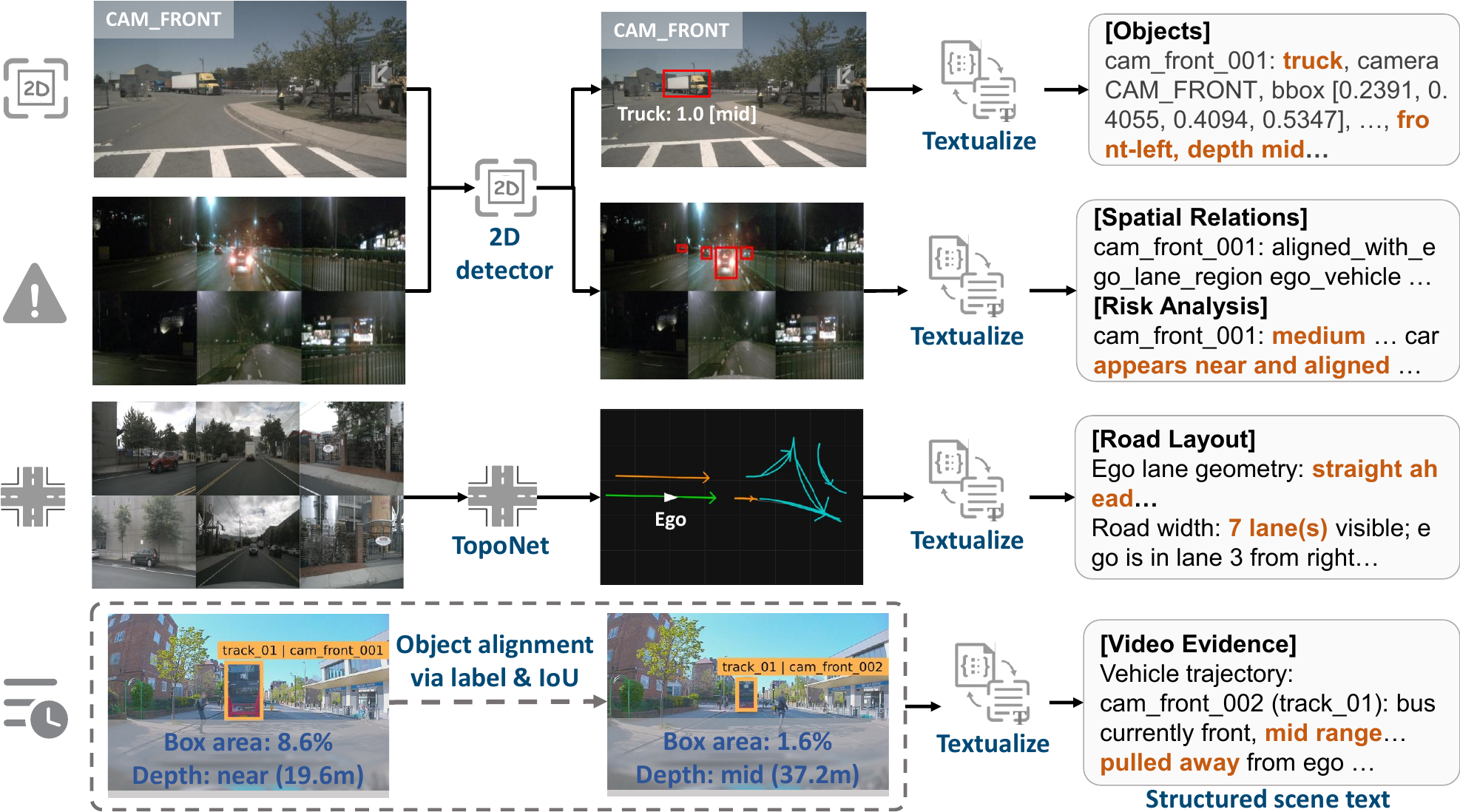}
    \caption{\textbf{Representative tool contracts and structured scene text syntax.}
    Each row traces a visual input through a tool and the textualizer. The
    examples cover all categories: object perception, road understanding, derived risk analysis, and temporal dynamics. Orange text marks the semantically important facts inserted into each fixed section template.}
    \label{fig:scene_text_examples}
    \vspace{-1em}
\end{figure}

\textbf{Category definition.}
Visual processing tools combine off-the-shelf vision models with deterministic algorithms for image processing, geometry, and temporal association. Each tool is an independently callable semantic interface; several tools may reuse the same model output. The underlying models are used as released; we assess what each tool supplies through the concept study in Sec.~\ref{sec:gain} and the pipeline's stability when tool outputs change under threshold shifts or visual corruption (details in appendix). The library has eight frame and three temporal tools, grouped by the information they provide. The frame categories describe objects and signals, roads and environment, and relations and risks; temporal tools add changes over time. Fig.~\ref{fig:scene_text_examples} shows representative contracts; the appendix gives their implementations.

\noindent\textbf{Object and signal perception tools.}
\texttt{get\_objects} uses Faster R-CNN~\cite{ren2015fasterrcnn} to detect traffic participants and control devices in the available camera views. Each detection records its category, confidence, camera identity, and normalized 2D box, from which coarse position and lane region are derived. \texttt{get\_wilddet3d} associates projected WildDet3D predictions~\cite{huang2026wilddet3d} with these detections to add finer categories, metric depth, and 3D orientation. \texttt{get\_traffic\_lights} reuses detected light and sign regions, estimates signal state from crop colors, and records its location and relevance to the ego vehicle. Simple geometric transforms of each 2D box also supply coarse depth order, complementing the available metric depth estimates. These interfaces share object records while exposing complementary identity, geometry, and control information, so the answering model can relate attributes to the same observed object.

\noindent\textbf{Road and environment understanding tools.}
\texttt{get\_scene\_condition} summarizes weather, illumination, visibility, road surface, and time of day from the front view, combining image statistics with optional CLIP scene classification~\cite{radford2021learning}. \texttt{get\_road\_layout} extracts visible lane boundaries and cues for crosswalks, intersections, and stop lines through image processing, abstaining when markings are weak. \texttt{get\_toponet} uses TopoNet~\cite{li2023toponet} on calibrated camera views to predict lane geometry and connectivity. The textualizer converts this output into lane count and relative order, ego lane geometry, curvature, and a coarse ego direction. The local and multiview interfaces remain separate because they provide different levels of road information: a lightweight estimate of visible markings and a richer description of lane topology.

\noindent\textbf{Relational and risk analysis tools.}
\texttt{get\_spatial\_relations} and \texttt{get\_risk\_analysis} apply deterministic rules to the shared object records without additional visual encoders. The former combines camera identity, box location, lane assignment, and depth to express relations such as whether an object lies ahead of the ego vehicle or aligns with its lane. The latter identifies potential conflicts, including nearby vulnerable road users and vehicles that may block the ego path, and reports the responsible object, risk type, reason, and confidence. Relations form level (iii) and risk statements level (iv) of Eq.~\ref{eq:drivetlm}; both are rule-derived from estimated states, and source identifiers preserve attribution to detections.

\begin{table*}[t!]
    \centering
    \caption{\textbf{Evaluations on DriveBench.} GPT-judge score, MCQ accuracy, and ROUGE-L on the clean set. \textbf{Bold}: best input setting within each backbone block, ties included; \colorbox{green!20}{shaded rows}: ours. \textbf{Avg.}: unweighted mean of the eight task metrics (latency excluded). $^{\dagger}$: reproduced from a released checkpoint; other baseline entries are published results.}
    \label{tab:benchmark_v2}
    \vspace{-0.2cm}
    \resizebox{.9\linewidth}{!}{\setlength{\tabcolsep}{0.1cm}\renewcommand{\arraystretch}{0.85}
    \begin{tabular}{r|r|c|c|cc|cc|cc|cc|c|c}
    \toprule
    \multirow{2}{*}{\textbf{Model}} & \multirow{2}{*}{\textbf{Size}} & \multirow{2}{*}{\textbf{Type}} & \multirow{2}{*}{\textbf{Input}} & \multicolumn{2}{c|}{\includegraphics[width=0.024\linewidth]{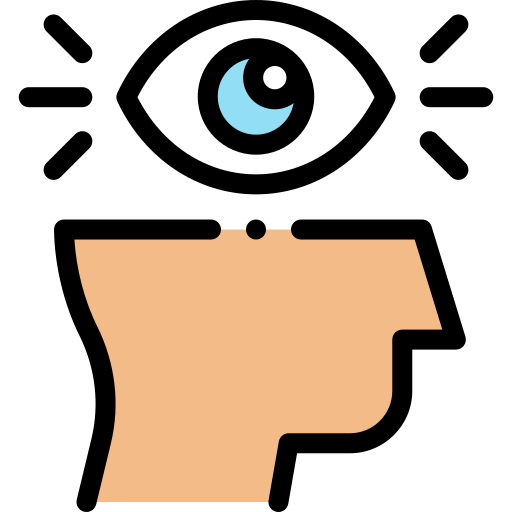}~\textbf{Perception}} & \multicolumn{2}{c|}{\includegraphics[width=0.024\linewidth]{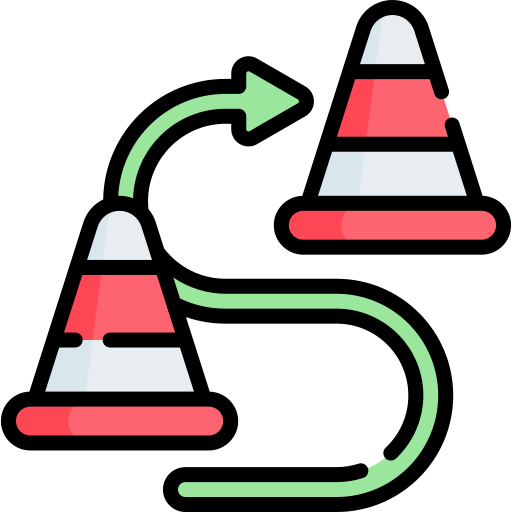}~\textbf{Prediction}} & \multicolumn{2}{c|}{\includegraphics[width=0.024\linewidth]{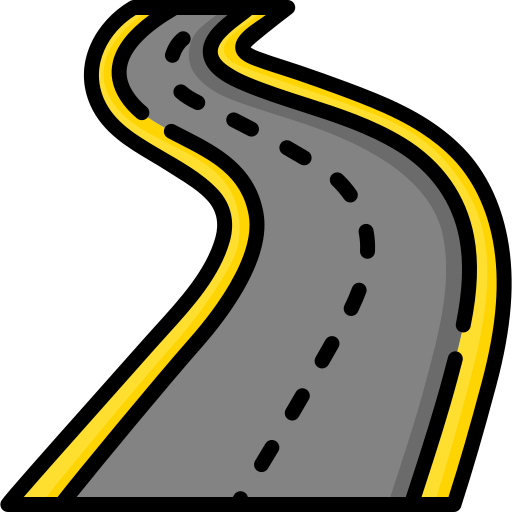}~\textbf{Planning}} & \multicolumn{2}{c|}{\includegraphics[width=0.024\linewidth]{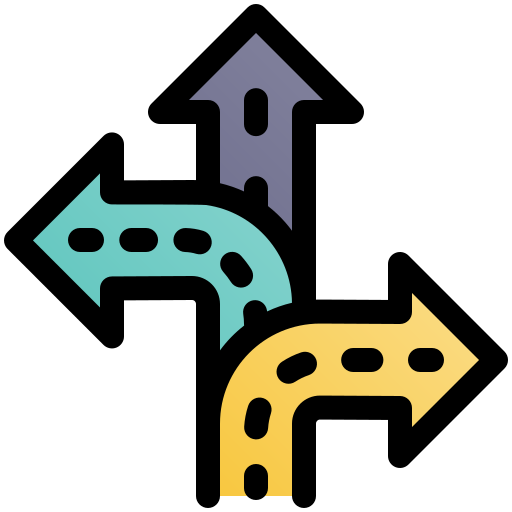}~\textbf{Behavior}} & \multirow{2}{*}{\textbf{Lat.} (s) $\downarrow$} & \multirow{2}{*}{\textbf{Avg.}}
    \\
    & & & & {GPT} & {MCQ} & {GPT} & {ROUGE-L} & {GPT} & {ROUGE-L} & {GPT} & {MCQ} & &
    \\\midrule\midrule
    \includegraphics[width=0.024\linewidth]{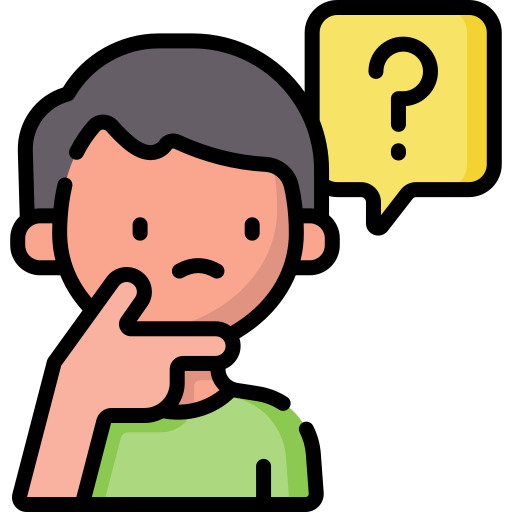}~{Human} & {-} & {-} & {Image} & {$47.7$} & {$93.3$} & {-} & {-} & {-} & {-} & {$69.5$} & {$66.7$} & - & {$69.3$}
    \\\midrule
    \textcolor{gray}{GPT-4o} & - & \textcolor{gray}{Zero-shot} & \textcolor{gray}{Image} & \textcolor{gray}{$35.4$} & \textcolor{gray}{$59.0$} & \textcolor{gray}{$51.3$} & \textcolor{gray}{$19.7$} & \textcolor{gray}{$75.8$} & \textcolor{gray}{$6.5$} & \textcolor{gray}{$45.4$} & \textcolor{gray}{$25.5$} & - & \textcolor{gray}{$39.8$}
    \\\midrule
    DriveLM & $7$ B & \multirow{4}{*}{Fine-tuned} & Image & $16.9$ & $40.0$ & ${44.3}$ & ${40.0}$ & ${68.7}$ & ${53.1}$ & ${42.8}$ & $44.0$ & - & ${43.7}$
    \\
    Dolphins & $7$ B &   & Image & $9.6$ & $7.0$ & $32.7$ & $25.2$ & $52.9$ & $12.9$ & $8.8$ & $0.5$ & - & $18.7$
    \\
    ReCogDrive & $8$ B &  & Image & ${65.0}$ & $57.5^{\dagger}$ & $49.3$ & $24.6^{\dagger}$ & ${70.2}$ & $9.0^{\dagger}$ & $42.4$ & $36.5^{\dagger}$ & - & ${44.3}$
    \\
    DriveAgent-R1 & $3$ B &  & Image & ${34.1}$ & - & $32.9$ & - & $61.9$ & - & ${43.7}$ & - & - & $43.2$
    \\
    \midrule
    \multirow{4}{*}{Qwen2.5-VL} & \multirow{4}{*}{$3$ B} & \multirow{4}{*}{Zero-shot} & Image & $33.3$ & $51.5$ & $19.2$ & $15.1$ & $28.5$ & $8.5$ & $27.7$ & $38.5$ & $2.0$ & $27.8$
    \\
    & & & Caption & $34.7$ & $49.5$ & $27.8$ & $25.3$ & $55.1$ & $\mathbf{10.8}$ & $39.0$ & $38.0$ & $\mathbf{1.6}$ & $35.0$
    \\
    &  &  & \oc \textbf{\rulebased (Ours)} & \oc $47.8$ & \oc $64.5$ & \oc $46.8$ & \oc $36.7$ & \oc $\mathbf{77.1}$ & \oc $8.0$ & \oc $\mathbf{60.3}$ & \oc $52.5$ & \oc $3.8$ & \oc $49.2$
    \\
    & & & \oc \textbf{\agentic (Ours)} & \oc $\mathbf{51.2}$ & \oc $\mathbf{65.0}$ & \oc $\mathbf{48.3}$ & \oc $\mathbf{38.6}$ & \oc $76.8$ & \oc $10.0$ & \oc $58.9$ & \oc $\mathbf{53.0}$ & \oc $1.7$ & \oc $\mathbf{50.2}$
    \\
    \midrule
    \multirow{3}{*}{LLaVA-1.6} & \multirow{3}{*}{$7$ B} & \multirow{3}{*}{Zero-shot} & Image & $\mathbf{48.7}$ & $53.0$ & $35.2$ & $18.3$ & $61.9$ & $5.5$ & $50.6$ & $41.5$ & $6.2$ & $39.3$
    \\
    & & & Caption & $39.0$ & $49.5$ & $33.5$ & $20.6$ & $57.8$ & $7.6$ & $36.4$ & $36.0$ & $9.0$ & $35.0$
    \\
    &  &  & \oc \textbf{\rulebased (Ours)} & \oc $46.0$ & \oc $\mathbf{64.5}$ & \oc $\mathbf{35.5}$ & \oc $\mathbf{37.7}$ & \oc $\mathbf{68.4}$ & \oc $\mathbf{8.6}$ & \oc $\mathbf{52.5}$ & \oc $\mathbf{50.5}$ & \oc $\mathbf{5.8}$ & \oc $\mathbf{45.5}$
    \\
    \midrule
    \multirow{4}{*}{InternVL3} & \multirow{4}{*}{$38$ B} & \multirow{4}{*}{Zero-shot} & Image & $58.7$ & $47.5$ & $48.5$ & $20.5$ & $82.8$ & $6.5$ & $58.7$ & $41.0$ & $8.0$ & $45.5$
    \\
    &  &  & Caption & $\mathbf{60.3}$ & $46.0$ & $42.2$ & $19.6$ & $78.3$ & $5.5$ & $56.9$ & $40.5$ & $13.8$ & $43.7$
    \\
    &  &  & \oc \textbf{\rulebased (Ours)} & \oc $59.2$ & \oc $64.5$ & \oc $\mathbf{54.8}$ & \oc $24.2$ & \oc $83.8$ & \oc $6.7$ & \oc $\mathbf{67.2}$ & \oc $\mathbf{52.5}$ & \oc $7.7$ & \oc $\mathbf{51.6}$
    \\
    &  &  & \oc \textbf{\agentic (Ours)} & \oc $58.7$ & \oc $\mathbf{65.0}$ & \oc $52.8$ & \oc $\mathbf{29.2}$ & \oc $\mathbf{85.7}$ & \oc $\mathbf{7.2}$ & \oc $60.8$ & \oc $49.0$ & \oc $\mathbf{5.3}$ & \oc $51.1$
    \\
    \midrule
    \multirow{2}{*}{Qwen3-LLM} & \multirow{2}{*}{$0.6$ B} & \multirow{2}{*}{Zero-shot} & \oc \textbf{\rulebased (Ours)} & \oc $\mathbf{41.7}$ & \oc $63.0$ & \oc $34.2$ & \oc $26.7$ & \oc $57.7$ & \oc $\mathbf{12.8}$ & \oc $45.5$ & \oc $47.0$ & \oc $3.1$ & \oc $41.1$
    \\
    & & & \oc \textbf{\agentic (Ours)} & \oc $38.8$ & \oc $\mathbf{64.5}$ & \oc $\mathbf{36.5}$ & \oc $\mathbf{35.2}$ & \oc $\mathbf{65.9}$ & \oc $12.0$ & \oc $\mathbf{49.0}$ & \oc $\mathbf{49.5}$ & \oc $\mathbf{1.5}$ & \oc $\mathbf{43.9}$
    \\
    \midrule
    \multirow{2}{*}{GPT-5.5} & \multirow{2}{*}{-} & \multirow{2}{*}{Zero-shot} & Image & - & $56.0$ & - & $17.0$ & - & $7.0$ & - & $44.5$ & - & -
    \\
    &  &  & \oc \textbf{\rulebased (Ours)} & \oc - & \oc $\mathbf{65.0}$ & \oc - & \oc $\mathbf{24.9}$ & \oc - & \oc $\mathbf{8.0}$ & \oc - & \oc $\mathbf{51.0}$ & \oc - & \oc -
    \\
    \bottomrule
  \end{tabular}}
  \vspace{-.6em}
  \end{table*}

\noindent\textbf{Temporal dynamics tools.}
The temporal tools associate consecutive detections by category, box overlap, and center displacement to form persistent tracks. \texttt{get\_traffic\_dynamics} combines changes in box scale, image trajectory, lane region, and available depth to describe whether a vehicle's relative gap opens, closes, or remains stable, together with reliable lateral motion and pose direction. \texttt{get\_pedestrian\_dynamics} uses lateral displacement and lane transitions to distinguish active crossing from static presence. \texttt{get\_signal\_dynamics} reports a signal transition only when reliable observations near the end of the clip disagree. These tools link historical changes to current objects when applicable, allowing temporal questions to be answered from explicit motion information. Relative trends are never interpreted as absolute speed, and current presence, count, and signal color remain anchored to the latest frame.

\subsection{Tool Selection Methods}

\noindent\textbf{\rulebased tool selection.}
The \rulebased variant executes the full frame tool pool independently of the question, allowing its outputs to be reused across questions about the same observation. A deterministic renderer retains the sections appropriate to the question type; for example, moving-status questions keep object and relation records but omit the ego and risk sections. When a question references an object by camera and image coordinates, the renderer binds it to the nearest detected box in that camera. For video, a fixed temporal pool processes aligned frame records before rendering. This strategy prioritizes information coverage without requiring the answering model to select tools.

\noindent\textbf{\agentic tool selection.}
The \agentic variant first asks the answering model to select tools~\cite{zhu2026depthagent} from their descriptions using the question and a schema-constrained list of tool names. A resolver adds required dependencies, such as \texttt{get\_objects} for the WildDet3D, relation, and risk tools, and executes only the resulting set in a fixed order. Their outputs use the same textualizer as \rulebased selection, isolating tool selection from representation, and skipping unused tools reduces both latency and irrelevant input. Both strategies share question-conditioned retention and interpretation rules; only \agentic selection also uses the question to control tool execution. This design makes the trade-off explicit: \rulebased selection maximizes reusable evidence coverage, whereas \agentic selection adds one tool-name-only model call to avoid unnecessary tool execution.

\subsection{Probing with Controlled Evidence}
\label{sec:interventions}

A VLM that answers from pixels is hard to probe: any change to its input alters both what it sees and what it must extract. \ours decouples these two stages. Since the answering model $M$ receives only the scene representation $s$ and the question $q$ (Eq.~\ref{eq:answer}), any difference between two answers comes from a difference in $s$. We build on this property through five controlled comparisons, each probing one aspect of the evidence while keeping the answering model $M$, question $q$, and the decoding stay fixed. To probe \emph{accuracy}, we replace the tool estimates of the queried object in $Z_q$ with its nuScenes ground-truth state, written in the same format, and ask whether wrong facts cause the errors (Sec.~\ref{sec:bottleneck}). To probe \emph{use}, we flip one fact that the question depends on, or change an irrelevant one such as the weather, and ask whether the model reads the facts it is given. To probe \emph{representation}, we write the same $Z_q$ as numeric records, as language, or as interpreted statements, or draw it on the image (Sec.~\ref{sec:gain}). To probe \emph{content}, we keep or remove one concept group such as road context, and ask which facts each task needs. To probe the role of \emph{pixels}, we supply the image together with $s$ and probe whether it adds information that the text lacks (Sec.~\ref{sec:complement}). None of these edits is possible with visual tokens without altering the images themselves; explicit, editable scene representations allow each intervention to be performed through a simple text edit.

\section{Experiments}
\label{sec:experiments}

\begin{table*}[t!]
  \centering
  \caption{\textbf{Evaluations on LingoQA.}
  Frames is the number of source frames. Within each backbone block, \textbf{bold} denotes the best evaluated setting for each metric, with lower latency preferred. \colorbox{green!20}{Shaded rows} are ours.}
  \vspace{-0.2cm}
  \label{tab:lingoqa}
  \resizebox{.85\linewidth}{!}{\setlength{\tabcolsep}{0.1cm}\renewcommand{\arraystretch}{0.85}
  \begin{tabular}{r|r|c|c|c|ccccc}
  \toprule
  \textbf{Model} & \textbf{Size} & \textbf{Type} & \textbf{Frames} & \textbf{Input} & \textbf{Lingo-J} $\uparrow$ & \textbf{BLEU-4} $\uparrow$ & \textbf{METEOR} $\uparrow$ & \textbf{CIDEr} $\uparrow$ & \textbf{Latency} (s) $\downarrow$
  \\\midrule\midrule
  {Human} & - & - & 5 & Raw frames & $96.6$ & $81.0$ & $52.9$ & $361.8$ & -
  \\
  \midrule
  LingoQA & - & Fine-tuned & 5 & Raw frames & ${60.8}$ & ${15.0}$ & ${18.6}$ & ${65.6}$ & -
  \\
  GPT-4V & - & Zero-shot & 5 & Raw frames & ${59.6}$ & ${6.3}$ & $12.3$ & ${42.8}$ & -
  \\
  \midrule
  \multirow{6}{*}{InternVL3} & \multirow{6}{*}{$2$ B} & \multirow{6}{*}{Zero-shot} & 5 & Raw frames & $42.6$ & $5.0$ & $\mathbf{15.0}$ & $30.8$ & $\mathbf{0.5}$
  \\
  & & & 5 & Caption & $44.8$ & $3.2$ & $13.9$ & $17.5$ & $1.0$
  \\
  & & & \oc 1 & \oc \textbf{\rulebased (Ours)} & \oc $43.0$ & \oc $5.7$ & \oc $13.4$ & \oc ${36.4}$ & \oc $1.0$
  \\
  & & & \oc 1 & \oc \textbf{\agentic (Ours)} & \oc $43.0$ & \oc $\textbf{6.1}$ & \oc $13.1$ & \oc $36.2$ & \oc ${0.7}$
  \\
  & & & \oc 5 & \oc \textbf{\rulebased (Ours)} & \oc $\textbf{52.8}$ & \oc $5.4$ & \oc $14.2$ & \oc $35.3$ & \oc $1.0$
  \\
  & & & \oc 5 & \oc \textbf{\agentic (Ours)} & \oc ${51.2}$ & \oc ${5.9}$ & \oc ${14.3}$ & \oc $\textbf{40.1}$ & \oc $1.0$
  \\
  \midrule
  \multirow{6}{*}{Qwen2.5-VL} & \multirow{6}{*}{$3$ B} & \multirow{6}{*}{Zero-shot} & 5 & Raw frames & $45.8$ & $5.0$ & ${14.6}$ & $25.2$ & $\mathbf{0.5}$
  \\
  & & & 5 & Caption & $45.0$ & $3.8$ & $14.2$ & $32.7$ & $1.3$
  \\
  & & & \oc 1 & \oc \textbf{\rulebased (Ours)} & \oc $49.0$ & \oc ${8.0}$ & \oc $\textbf{14.8}$ & \oc ${45.7}$ & \oc $0.9$
  \\
  & & & \oc 1 & \oc \textbf{\agentic (Ours)} & \oc $48.6$ & \oc $7.4$ & \oc $14.2$ & \oc $41.9$ & \oc $\textbf{0.5}$
  \\
  & & & \oc 5 & \oc \textbf{\rulebased (Ours)} & \oc $\textbf{55.2}$ & \oc $7.7$ & \oc $14.3$ & \oc $44.7$ & \oc $1.0$
  \\
  & & & \oc 5 & \oc \textbf{\agentic (Ours)} & \oc ${54.2}$ & \oc $\textbf{8.1}$ & \oc $14.4$ & \oc $\textbf{46.0}$ & \oc $1.0$
  \\
  \midrule
  \multirow{4}{*}{LLaVA-1.6} & \multirow{4}{*}{$7$ B} & \multirow{4}{*}{Zero-shot} & 5 & Raw frames & $48.6$ & $1.7$ & $12.5$ & $8.3$ & $5.4$
  \\
  & & & 5 & Caption & $41.2$ & $2.2$ & $13.4$ & $11.2$ & $11.8$
  \\
  & & & \oc 1 & \oc \textbf{\rulebased (Ours)} & \oc $45.2$ & \oc $4.8$ & \oc $14.6$ & \oc $\mathbf{38.5}$ & \oc $\mathbf{1.7}$
  \\
  & & & \oc 5 & \oc \textbf{\rulebased (Ours)} & \oc $\mathbf{52.8}$ & \oc $\mathbf{5.0}$ & \oc $\mathbf{14.8}$ & \oc $38.1$ & \oc $2.0$
  \\
  \bottomrule
\end{tabular}}
\vspace{-1em}
\end{table*}

\textbf{Implementation details.}
We evaluate on \drivebench~\cite{xie2025drivebench} and the \lingoqa validation split~\cite{marcu2024lingoqa}, reporting their official GPT-judge and Lingo-Judge. Alongside these judges, we report metrics computed directly on the answers: MCQ accuracy and, for open-ended answers, ROUGE-L and BLEU-4.
Answering backbones are frozen Qwen2.5-VL~\cite{bai2025qwen25vl}, LLaVA-1.6~\cite{liu2024llavanext}, InternVL3~\cite{zhu2025internvl3}, the text-only Qwen3~\cite{yang2025qwen3}, and GPT-5.5 via API; baselines are GPT-4o/4V~\cite{achiam2023gpt} and fine-tuned driving models DriveLM~\cite{sima2023drivelm}, Dolphins~\cite{ma2023dolphins}, ReCogDrive~\cite{li2025recogdrive}, DriveAgent-R1~\cite{zheng2026driveagentr1}, and LingoQA~\cite{marcu2024lingoqa}. Zero-shot denotes backbones without driving-specific fine-tuning. Within each backbone, Image feeds the source views directly, and Caption, a text-only control, replaces them with a caption from the same backbone.
Runs use H100 GPUs, batch size one, greedy decoding, and vLLM~\cite{kwon2023efficient}; input methods share the same backend and source resolution per backbone. Latency covers input construction and answer inference over the full split, excluding initialization and offline scoring. The appendix details the protocol, metrics, and MCQ extractor.

\noindent\textbf{Configuration development.}
We develop the \ours configuration, including tool settings, thresholds, textual templates, driving-level rule parameters, and the agentic routing prompt, on a development set of $200$ questions from $100$ DriveLM-nuScenes v1.1 training keyframes~\cite{sima2023drivelm}, drawn from $100$ scenes (details in appendix). We then freeze this configuration and apply it unchanged to both unseen benchmarks, with one tool library and one set of parameters shared by rule-based and agentic selection. 

\subsection{Can Scene Text Alone Outperform the Image?}

\noindent\textbf{Results on \drivebench.}
Tab.~\ref{tab:benchmark_v2} tests whether \scenetext alone can substitute for the images. It improves performance across all backbones, raising the average for the $3$B model by more than $20$ points. In contrast, captions generated by the same backbone perform substantially worse, indicating that the gains arise from the structured scene information extracted by the tools rather than from textual descriptions alone. The gain is the largest for the smallest VLM, holds at $38$B and for GPT-5.5, and enables the text-only Qwen3-0.6B exceed raw-image Qwen2.5-VL-3B on all eight metrics; the appendix extends this to $15$ answering models. Both MCQ gains are significant at every scale (details in appendix). \rulebased and \agentic reach similar accuracy, and \agentic lowers latency by running fewer tools (details in appendix). DriveLM, fine-tuned on data close to \drivebench, has the highest ROUGE-L, which rewards matching the reference wording, yet every \ours configuration answers more MCQs correctly. Under five visual corruptions, agentic \ours keeps about $93\%$ of its clean GPT score (details in appendix).

\begin{table}[t!]
  \centering
  \caption{\textbf{Training-free baselines on the same tool outputs.} All rows use InternVL3-38B and, except raw images, the cached tool outputs of \ours; the baselines adapt the cited prompting methods to these outputs without in-context examples. Metrics follow Tab.~\ref{tab:benchmark_v2}, and \emph{Avg.} is their unweighted mean.}
  \label{tab:evidence_channel}
  \vspace{-.5em}
  \resizebox{\linewidth}{!}{\setlength{\tabcolsep}{0.1cm}%
  \begin{tabular}{lrrrrr}
  \toprule
  Input & \begin{tabular}[c]{@{}c@{}}Perc.\\MCQ\end{tabular} & \begin{tabular}[c]{@{}c@{}}Pred.\\ROUGE-L\end{tabular} & \begin{tabular}[c]{@{}c@{}}Plan.\\ROUGE-L\end{tabular} & \begin{tabular}[c]{@{}c@{}}Beh.\\MCQ\end{tabular} & Avg. \\
  \midrule
  Raw images & 47.5 & 20.5 & 6.5 & 41.0 & 28.9 \\
  Tool-annotated images~\cite{yang2023som,hu2024sketchpad} & 46.5 & 20.1 & 7.1 & 46.5 & 30.1 \\
  V*-style 2$\times$ zoom-in~\cite{wu2024vstar} & 50.5 & 21.8 & 6.6 & 40.5 & 29.9 \\
  Images + P$^2$ programs~\cite{janjua2026p2} & 50.0 & 20.9 & \textbf{7.2} & 41.0 & 29.8 \\
  Images + scene graph~\cite{mitra2024ccot} & 49.5 & 21.0 & 7.0 & 47.0 & 31.1 \\
  \midrule
  \oc \ours (\rulebased) & \oc \textbf{64.5} & \oc \textbf{24.2} & \oc 6.7 & \oc \textbf{52.5} & \oc \textbf{37.0} \\
  \bottomrule
  \end{tabular}}
  \vspace{-1.8em}
  \end{table}

\noindent\textbf{Results on \lingoqa.}
Tab.~\ref{tab:lingoqa} separates frame evidence from temporal evidence, with raw video answered under the same response schema as the \scenetext. Final-frame text alone stays close to raw five-frame video, while adding temporal tools raises Lingo-J at every size and gives each backbone its best score, significantly so at $3$B. The extra points therefore come from the temporal records, and they are largest on questions about vehicle gaps, ego actions, and pedestrians. Temporal evidence alone falls well below its combination with frame evidence (details in appendix), so motion cues work best when anchored to the current scene.

\noindent\textbf{Training-free baselines.}
Tab.~\ref{tab:evidence_channel} holds the tool outputs fixed and compares \ours with zero-shot adaptations of prompting methods: region marks drawn on the frames, a 2$\times$ crop centered on the queried point as in V*, and P$^2$ programs or a CCoT-style scene graph beside the images. All four stay within three Perception points of raw images and gain at most six Behavior points. \ours leads both MCQ tasks by a wide margin: the same tool outputs pay off once they are organized for the question (Sec.~\ref{sec:gain}).

\takeawayonly{Tool-derived scene text alone outperforms visual input and prompting methods from small VLMs to frontier models.}

\subsection{What Must the Text Contain?}
\label{sec:gain}

Given fixed tool outputs, this section investigates how to represent the extracted evidence and what scene facts to include. We use Qwen2.5-VL-3B with rule-based selection on clean \drivebench unless noted; Perception and Behavior report balanced accuracy (details in appendix), and Prediction and Planning use GPT score.

\begin{table}[t!]
  \centering
  \caption{\textbf{Evidence construction stages.} In (a), S1 to S3 jointly change rendering, selection, and identifiers. S3 is \ours with the $\Phi_{\mathrm{int}}$ sections deleted, keeping levels (i) to (iii) of Eq.~\ref{eq:drivetlm}; the last row of (a) thus isolates interpretation. bAcc: balanced accuracy. The appendix splits this step.}
  \vspace{-.5em}
  \label{tab:evidence_stages}
  \begin{subtable}[t]{\linewidth}
  \centering
  \caption{\drivebench: frame evidence}
  \label{tab:evidence_stages_drivebench}
  \resizebox{\linewidth}{!}{\setlength{\tabcolsep}{0.1cm}\renewcommand{\arraystretch}{0.9}%
  \begin{tabular}{clrrrr}
  \toprule
  Stage & Evidence & \begin{tabular}[c]{@{}c@{}}Perc.\\ bAcc\end{tabular} & \begin{tabular}[c]{@{}c@{}}Pred.\\ GPT\end{tabular} & \begin{tabular}[c]{@{}c@{}}Plan.\\ GPT\end{tabular} & \begin{tabular}[c]{@{}c@{}}Beh.\\ bAcc\end{tabular} \\
  \midrule
  -- & Question only & 32.5 & 0.0 & 45.7 & 28.4 \\
  -- & Raw image & 34.0 & 19.2 & 28.5 & 40.0 \\
  \midrule
  S1 & Numeric tool outputs & 48.1 & 42.8 & 61.5 & 35.1 \\
  S2 & S1 $+$ language and pruning & 47.1 & 42.5 & 72.3 & 51.2 \\
  S3 & S2 $+$ identifiers/heading & 53.4 & 42.9 & 69.6 & 49.6 \\
  \oc \textbf{\ours} & \oc S3 $+$ interpretation (iv, v) & \oc \textbf{60.1} & \oc \textbf{46.8} & \oc \textbf{77.1} & \oc \textbf{52.4} \\
  \bottomrule
  \end{tabular}}
  \end{subtable}

  \vspace{0.5em}
  \begin{subtable}[t]{\linewidth}
  \centering
  \caption{\lingoqa: video evidence}
  \label{tab:evidence_stages_lingoqa}
  \resizebox{\linewidth}{!}{\renewcommand{\arraystretch}{0.9}\setlength{\tabcolsep}{10.6pt}%
  \begin{tabular}{clr}
  \toprule
  Stage & Evidence & Lingo-J \\
  \midrule
  -- & Question only & 27.2 \\
  -- & Raw video & 45.8 \\
  \midrule
  S1 & Frame scene text & 47.8 \\
  \oc \textbf{\ours-Frame} & \oc S1 $+$ interpretation (iv, v) & \oc 49.0 \\
  \midrule
  S2 & S1 $+$ temporal scene text & 51.2 \\
  \oc \textbf{\ours-Video} & \oc S2 $+$ interpretation (iv, v) & \oc \textbf{55.2} \\
  \bottomrule
  \end{tabular}}
  \end{subtable}
  \vspace{-1.5em}
  \end{table}

\noindent\textbf{Interpreting tool outputs.}
Tab.~\ref{tab:evidence_stages} builds the text from fixed tool outputs in steps. Writing the numeric records (S1) as language and keeping only the sections a question needs (S2) raises Planning and Behavior by more than $10$ points each. Scene evidence alone (S3) beats raw images on every task and brings half the Perception gain over S2. Interpretation matters most on Perception: on the same records, interpreting the queried object's raw 3D measurements raises bAcc by $9.1$ (details in appendix). For video, temporal records add to frame text, and the same rules add further (Tab.~\ref{tab:evidence_stages_lingoqa}).

\begin{table}[t!]
  \centering
  \caption{\textbf{Information contribution.} \emph{Sufficiency} (Suff.) is the score with only one concept minus the question-only score; \emph{Necessity} (Nec.) is the all-concept score minus the score without that concept and its dependents. Positive values indicate useful evidence; \textbf{bold}: largest sufficiency per task. The question-only Prediction score is $0.0$ (judge refusals), inflating every Prediction sufficiency.}
  \label{tab:information_importance}
  \vspace{-.3em}
  \resizebox{\linewidth}{!}{\setlength{\tabcolsep}{0.1cm}%
  \begin{tabular}{lcccccccc}
  \toprule
  \multirow{2}{*}{Evidence concept} & \multicolumn{2}{c}{Perc. bAcc} & \multicolumn{2}{c}{Pred. GPT} & \multicolumn{2}{c}{Plan. GPT} & \multicolumn{2}{c}{Beh. bAcc} \\
  \cmidrule(lr){2-3}\cmidrule(lr){4-5}\cmidrule(lr){6-7}\cmidrule(lr){8-9}
   & Suff. & Nec. & Suff. & Nec. & Suff. & Nec. & Suff. & Nec. \\
  \midrule
  \makecell[l]{Object identity\\and category} & +16.4 & +4.2 & +46.2 & +1.0 & +8.9 & +0.6 & +1.4 & -5.5 \\
  \cmidrule{1-9}
  \makecell[l]{3D geometry\\and orientation} & +4.6 & -8.7 & +38.7 & -0.2 & +20.0 & +2.2 & +6.6 & -4.6 \\
  \cmidrule{1-9}
  \makecell[l]{Road and\\control context} & +0.0 & +0.8 & +37.3 & +8.6 & +26.3 & +4.1 & \textbf{+17.5} & +1.2 \\
  \cmidrule{1-9}
  \makecell[l]{Object--ego\\spatial relations} & \textbf{+17.1} & -4.4 & \textbf{+48.7} & -7.1 & +27.2 & +6.2 & +8.2 & -7.2 \\
  \cmidrule{1-9}
  \makecell[l]{Ego context\\and risk (iv)} & +0.0 & +0.0 & +42.4 & -2.2 & \textbf{+30.8} & +3.5 & +5.3 & -4.7 \\
  \bottomrule
  \end{tabular}}
  \vspace{-1em}
  \end{table}

\noindent\textbf{Selecting facts for the question.}
Tab.~\ref{tab:information_importance} gives the model one evidence concept at a time (sufficiency) or removes one (necessity). The most useful concept depends on the task: spatial relations for Perception and Prediction, road and control context for Behavior, and ego context and risk for Planning. Several concepts that help on their own lower the score when combined with other information, which is why the text keeps only the relevant facts to a question.

\begin{figure}[t!]
  \centering
  \includegraphics[width=\linewidth]{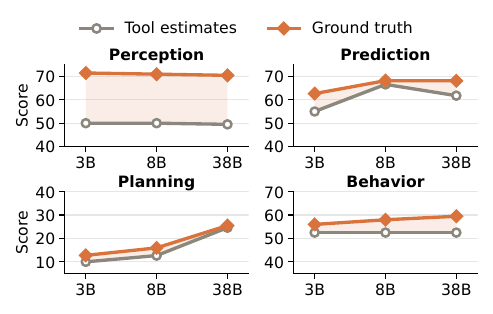}
  \vspace{-1.5em}
  \caption{\textbf{Tool estimates versus ground truth.} Each panel reports one \drivebench task for Qwen2.5-VL-3B, Qwen3-VL-8B, and InternVL3-38B, given the same text format with tool estimates or nuScenes ground-truth states. Open-ended questions use the content scores defined in the appendix.}
  \label{fig:gt_vs_tool}
  \vspace{-1em}
\end{figure}

\begin{figure*}[t!]
  \centering
  \includegraphics[width=0.75\linewidth]{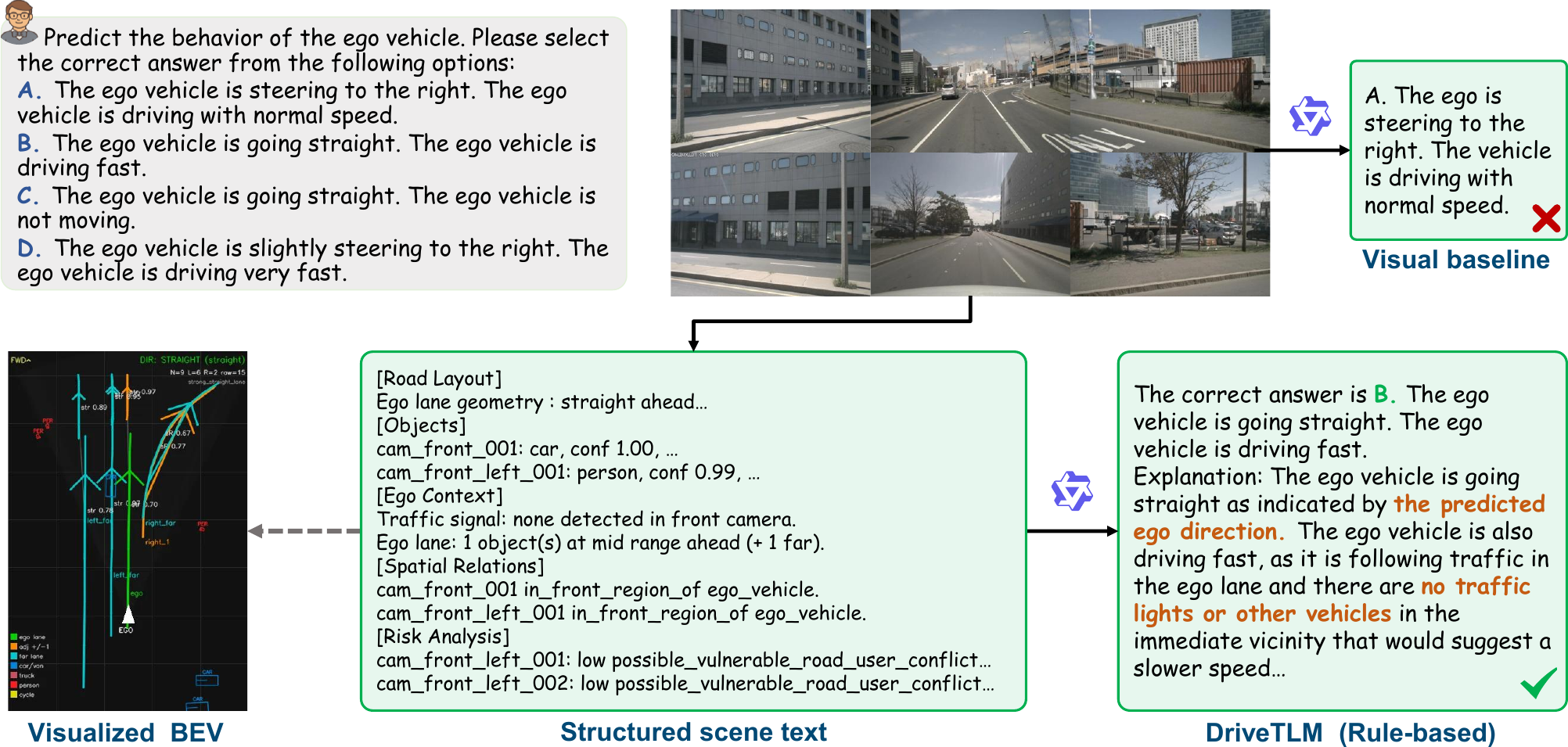}
  \caption{\textbf{A qualitative example on \drivebench.} The visual baseline
  selects the wrong behavior, whereas \ours~\rulebased answers correctly using
  \scenetext. The BEV rendered from this text illustrates the extracted geometry
  and spatial relations it preserves.}
  \label{fig:examples}
  \vspace{-.5em}
\end{figure*}

\takeawayonly{The form of the evidence matters: tool outputs help most once they are interpreted to retain question-relevant facts.}

\subsection{Where Do VLMs Fail?}
\label{sec:bottleneck}

Since this \scenetext can replace the image, it lets us distinguish perception errors (incorrectly extracted facts) from reasoning errors (incorrect use of correct facts). To answer our central question, we fix the format and vary one component at a time: ground-truth states correct the extracted facts, while a larger answering model improves their use. Their gains show what limits each task.

\noindent\textbf{Perception versus reasoning.}
Fig.~\ref{fig:gt_vs_tool} plots each task for three answering models, given text in the same format with either tool estimates or ground-truth states. On Perception, ground truth lifts every model by about 20 points, while the three models score alike under either input: the 38B model loses as much to wrong facts as the 3B. Behavior shows the same tie under tool estimates, and both Prediction and Behavior gain from ground truth for every model. Planning is the exception: correct facts add only a few points, whereas the score roughly doubles from 3B to 38B, so its errors come mainly from reasoning. Perception thus remains the main bottleneck at every model size, and only planning relies heavily on the answering model's reasoning.

\noindent\textbf{Reasoning over the given facts.}
To check that answers depend on the facts supplied, Tab.~\ref{tab:evidence_use} edits one fact in otherwise identical text. Flipping the fact that the question asks about changes the answer in $57.0$ to $93.4\%$ of cases, whereas changing only the weather leaves $77.0$ to $97.0\%$ of answers unchanged (details in appendix). The model thus follows the queried fact and stays stable under an irrelevant edit, so wrong facts in the text carry over to its answers.

\takeawayonly{Perception remains the main bottleneck at every model size: correct facts help every task at every size, while a larger model mainly helps planning.}

\begin{table}[t!]
\centering
\caption{\textbf{Matched single-fact evidence interventions.} Sensitivity is the
percentage of answers that change when the queried fact is reversed; invariance
is the percentage that remain unchanged after an irrelevant weather edit.
Margin $=$ sensitivity $+$ invariance $-100$, so positive values indicate a
selective response to the relevant fact.}
\label{tab:evidence_use}
\vspace{-.5em}
\resizebox{.88\linewidth}{!}{\setlength{\tabcolsep}{0.1cm}%
\begin{tabular}{lrrrr}
\toprule
Question template & $n$ & Sensitivity & Invariance & Margin \\
\midrule
Notice/action & 61 & \textbf{93.4} & 77.0 & \textbf{70.4} \\
Behavior & 200 & 74.0 & 92.5 & 66.5 \\
Sign or barrier & 200 & 68.5 & \textbf{97.0} & 65.5 \\
Moving status & 200 & 57.0 & 88.0 & 45.0 \\
\bottomrule
\end{tabular}}
\vspace{-.8em}
\end{table}

\subsection{Can Scene Text Complement the Image?}
\label{sec:complement}

Text alone keeps the diagnosis clean, but \ours also accepts images beside its text. Tab.~\ref{tab:complement} gives each backbone its visual input, the \rulebased text, or both. Combining the two gives every backbone its best \drivebench average, $7.1$ to $13.9$ points above images alone. On \lingoqa, adding the frames to the text helps at every size, by $4.0$ to $11.0$ Lingo-J points. Many open-ended video questions go beyond the tool vocabulary, so the frames add what the text lacks.

\begin{table}[t!]
  \centering
  \caption{\textbf{Scene text together with pixels.} Text is \rulebased \ours, and the \drivebench average follows Tab.~\ref{tab:evidence_channel} (per task in the appendix); \textbf{bold} marks the best input.}
  \label{tab:complement}
  \vspace{-.5em}
  \resizebox{\linewidth}{!}{\setlength{\tabcolsep}{0.1cm}%
  \begin{tabular}{lrcc}
  \toprule
  \multirow{2}{*}{Model} & \multirow{2}{*}{Size} & \drivebench Avg. & \lingoqa Lingo-J \\
  & & Image / Text / Both & Frames / Text / Both \\
  \midrule
  InternVL3 & $2$ B & 30.6 / 37.1 / \textbf{37.7} & 42.6 / 52.8 / \textbf{57.0} \\
  Qwen2.5-VL & $7$ B & 31.8 / 36.7 / \textbf{45.7} & 52.2 / 53.0 / \textbf{64.0} \\
  InternVL3 & $38$ B & 28.9 / 37.0 / \textbf{40.4} & 54.0 / 56.4 / \textbf{60.4} \\
  \bottomrule
  \end{tabular}}
  \vspace{-1.3em}
\end{table}

\noindent\textbf{Qualitative results.}
In Fig.~\ref{fig:examples}, the visual baseline predicts a right turn, whereas \scenetext describes the straight ego trajectory and supports the correct answer. The appendix gives further frame and video examples.

\section{Conclusion}

\ours investigates whether driving VQA is limited by recovering scene facts or by reasoning with them. Since tool-derived \scenetext outperforms images and matched prompting baselines, it can replace the image as a controlled interface for diagnosis. Using this interface, we find that tool outputs are most effective when interpreted and filtered to retain only question-relevant facts. With the text representation fixed, ground-truth scene facts improve performance across all tasks, whereas larger answering models primarily benefit Planning. This indicates that perception remains the main bottleneck across model sizes. Adding the images back still helps on open-ended video questions, so better scene recovery must also capture details beyond the tools' vocabulary. Newer tools and models can be plugged in without training.

\clearpage
\section*{LLM Usage Statement}
We used Claude Opus 5.5 to search for literature for the related work, to polish the manuscript, and to assist with code implementation. The authors manually verified all of its outputs, including every retrieved reference, edited passage, and piece of generated code. LLMs and VLMs used as answering models, as tool selectors, and as evaluation judges are described in Secs.~\ref{sec:methods} and~\ref{sec:experiments}. The authors take full responsibility for the content of this work.

{
    \small
    \bibliographystyle{ieeenat_fullname_unsrt}
    \bibliography{main}

@misc{liu2024llavanext,
    title={LLaVA-NeXT: Improved reasoning, OCR, and world knowledge},
    url={https://llava-vl.github.io/blog/2024-01-30-llava-next},
    author={Liu, Haotian and Li, Chunyuan and Li, Yuheng and Li, Bo and Zhang, Yuanhan and Shen, Sheng and Lee, Yong Jae},
    month={January},
    year={2024}
}

@inproceedings{fu2024drive,
  title={Drive like a human: Rethinking autonomous driving with large language models},
  author={Fu, Daocheng and Li, Xin and Wen, Licheng and Dou, Min and Cai, Pinlong and Shi, Botian and Qiao, Yu},
  booktitle={2024 IEEE/CVF Winter Conference on Applications of Computer Vision Workshops (WACVW)},
  pages={910--919},
  year={2024},
  organization={IEEE}
}

@article{ma2023dolphins,
  title={Dolphins: Multimodal language model for driving},
  author={Ma, Yingzi and Cao, Yulong and Sun, Jiachen and Pavone, Marco and Xiao, Chaowei},
  journal={arXiv preprint arXiv:2312.00438},
  year={2023}
}

@article{tian2024drivevlm,
  title={Drivevlm: The convergence of autonomous driving and large vision-language models},
  author={Tian, Xiaoyu and Gu, Junru and Li, Bailin and Liu, Yicheng and Wang, Yang and Zhao, Zhiyong and Zhan, Kun and Jia, Peng and Lang, Xianpeng and Zhao, Hang},
  journal={arXiv preprint arXiv:2402.12289},
  year={2024}
}

@inproceedings{sima2023drivelm,
  title={Drivelm: Driving with graph visual question answering},
  author={Sima, Chonghao and Renz, Katrin and Chitta, Kashyap and Chen, Li and Zhang, Hanxue and Xie, Chengen and Bei{\ss}wenger, Jens and Luo, Ping and Geiger, Andreas and Li, Hongyang},
  booktitle={European Conference on Computer Vision},
  pages={256-274},
  year={2024}
}

@article{achiam2023gpt,
  title={Gpt-4 technical report},
  author={Achiam, Josh and Adler, Steven and Agarwal, Sandhini and Ahmad, Lama and Akkaya, Ilge and Aleman, Florencia Leoni and Almeida, Diogo and Altenschmidt, Janko and Altman, Sam and Anadkat, Shyamal and others},
  journal={arXiv preprint arXiv:2303.08774},
  year={2023}
}

@inproceedings{qian2024nuscenes,
  title={Nuscenes-qa: A multi-modal visual question answering benchmark for autonomous driving scenario},
  author={Qian, Tianwen and Chen, Jingjing and Zhuo, Linhai and Jiao, Yang and Jiang, Yu-Gang},
  booktitle={AAAI Conference on Artificial Intelligence},
  year={2024}
}

@article{xu2024drivegpt4,
  title={Drivegpt4: Interpretable end-to-end autonomous driving via large language model},
  author={Xu, Zhenhua and Zhang, Yujia and Xie, Enze and Zhao, Zhen and Guo, Yong and Wong, Kwan-Yee K and Li, Zhenguo and Zhao, Hengshuang},
  journal={IEEE Robotics and Automation Letters},
  volume={9},
  number={10},
  pages={8186-8193},
  year={2024},
}

@inproceedings{radford2021learning,
  title={Learning transferable visual models from natural language supervision},
  author={Radford, Alec and Kim, Jong Wook and Hallacy, Chris and Ramesh, Aditya and Goh, Gabriel and Agarwal, Sandhini and Sastry, Girish and Askell, Amanda and Mishkin, Pamela and Clark, Jack and Krueger, Gretchen and Sutskever, Ilya},
  booktitle={International Conference on Machine Learning},
  pages={8748--8763},
  year={2021},
  organization={PMLR}
}

@inproceedings{shao2024lmdrive,
  title={Lmdrive: Closed-loop end-to-end driving with large language models},
  author={Shao, Hao and Hu, Yuxuan and Wang, Letian and Song, Guanglu and Waslander, Steven L and Liu, Yu and Li, Hongsheng},
  booktitle={IEEE/CVF Conference on Computer Vision and Pattern Recognition},
  pages={15120--15130},
  year={2024}
}

@article{zhu2025internvl3,
  title={Internvl3: Exploring advanced training and test-time recipes for open-source multimodal models},
  author={Zhu, Jinguo and Wang, Weiyun and Chen, Zhe and Liu, Zhaoyang and Ye, Shenglong and Gu, Lixin and Tian, Hao and Duan, Yuchen and Su, Weijie and Shao, Jie and others},
  journal={arXiv preprint arXiv:2504.10479},
  year={2025}
}

@article{zhu2026depthagent,
  title={{DepthAgent}: Towards Better Universal Depth Estimation via Sample-wise Expert Selection},
  author={Zhu, Jie and Ganesan, Girish Chandar and Liu, Xiaoming},
  journal={arXiv preprint arXiv:2605.23281},
  year={2026}
}

@inproceedings{zhang2026monoia,
  title={Towards Intrinsic-Aware Monocular {3D} Object Detection},
  author={Zhang, Zhihao and Kumar, Abhinav and Liu, Xiaoming},
  booktitle={IEEE/CVF Conference on Computer Vision and Pattern Recognition},
  year={2026}
}

@article{mao2023gpt,
  title={Gpt-driver: Learning to drive with gpt},
  author={Mao, Jiageng and Qian, Yuxi and Ye, Junjie and Zhao, Hang and Wang, Yue},
  journal={arXiv preprint arXiv:2310.01415},
  year={2023}
}

@article{gopalkrishnan2024multi,
  title={Multi-Frame, Lightweight \& Efficient Vision-Language Models for Question Answering in Autonomous Driving},
  author={Gopalkrishnan, Akshay and Greer, Ross and Trivedi, Mohan},
  journal={arXiv preprint arXiv:2403.19838},
  year={2024}
}

@inproceedings{chen2024driving,
  title={Driving with llms: Fusing object-level vector modality for explainable autonomous driving},
  author={Chen, Long and Sinavski, Oleg and H{\"u}nermann, Jan and Karnsund, Alice and Willmott, Andrew James and Birch, Danny and Maund, Daniel and Shotton, Jamie},
  booktitle={IEEE International Conference on Robotics and Automation},
  pages={14093--14100},
  year={2024},
}

@inproceedings{marcu2024lingoqa,
  title={LingoQA: Visual question answering for autonomous driving},
  author={Marcu, Ana-Maria and Chen, Long and H{\"u}nermann, Jan and Karnsund, Alice and Hanotte, Benoit and Chidananda, Prajwal and Nair, Saurabh and Badrinarayanan, Vijay and Kendall, Alex and Shotton, Jamie and others},
  booktitle={European Conference on Computer Vision},
  pages={252--269},
  year={2024},
}

@inproceedings{kwon2023efficient,
  title={Efficient Memory Management for Large Language Model Serving with PagedAttention},
  author={Woosuk Kwon and Zhuohan Li and Siyuan Zhuang and Ying Sheng and Lianmin Zheng and Cody Hao Yu and Joseph E. Gonzalez and Hao Zhang and Ion Stoica},
  booktitle={Proceedings of the ACM SIGOPS 29th Symposium on Operating Systems Principles},
  year={2023}
}

@article{guo2024drivemllm,
  title={DriveMLLM: A Benchmark for Spatial Understanding with Multimodal Large Language Models in Autonomous Driving},
  author={Guo, Xianda and Zhang, Ruijun and Duan, Yiqun and He, Yuhang and Zhang, Chenming and Liu, Shuai and Chen, Long},
  journal={arXiv preprint arXiv:2411.13112},
  year={2024}
}

@inproceedings{xie2025drivebench,
  title={Are vlms ready for autonomous driving? an empirical study from the reliability, data, and metric perspectives},
  author={Xie, Shaoyuan and Kong, Lingdong and Dong, Yuhao and Sima, Chonghao and Zhang, Wenwei and Chen, Qi Alfred and Liu, Ziwei and Pan, Liang},
  booktitle={ICCV},
  year={2025},
  organization={IEEE}
}

@article{yu2025waymoqa,
  title={Waymoqa: A multi-view visual question answering dataset for safety-critical reasoning in autonomous driving},
  author={Yu, Seungjun and Lee, Seonho and Kim, Namho and Shin, Jaeyo and Park, Junsung and Ryu, Wonjeong and Jung, Raehyuk and Shim, Hyunjung},
  journal={arXiv preprint arXiv:2511.20022},
  year={2025}
}

@article{vo2026drivespatial,
  title={DRIVESPATIAL: A Benchmark for Spatiotemporal Intelligence in VLMs for Autonomous Driving},
  author={Vo, Hao and Vo, Khoa and Nguyen, Phu Loc and Tran, Sieu and Nguyen, Duc Minh and Cuong, Ngo Xuan and Gawugah, Gladys and Godavarthi, Sreevenkata Anjani Tishita and Rainwater, Chase and Bui, Nghi DQ and others},
  journal={arXiv preprint arXiv:2605.23176},
  year={2026}
}

@inproceedings{zeng2025dvbench,
  title={Are vision llms road-ready? a comprehensive benchmark for safety-critical driving video understanding},
  author={Zeng, Tong and Wu, Longfeng and Shi, Liang and Zhou, Dawei and Guo, Feng},
  booktitle={Proceedings of the 31st ACM SIGKDD Conference on Knowledge Discovery and Data Mining V. 2},
  pages={5972--5983},
  year={2025}
}

@inproceedings{kim2025vru,
  title={Vru-accident: A vision-language benchmark for video question answering and dense captioning for accident scene understanding},
  author={Kim, Younggun and Abdelrahman, Ahmed S and Abdel-Aty, Mohamed},
  booktitle={2025 IEEE/CVF International Conference on Computer Vision Workshops (ICCVW)},
  pages={772--782},
  year={2025},
  organization={IEEE}
}

@inproceedings{li2025recogdrive,
  title={ReCogDrive: A Reinforced Cognitive Framework for End-to-End Autonomous Driving},
  author={Li, Yongkang and Xiong, Kaixin and Guo, Xiangyu and Li, Fang and Yan, Sixu and Xu, Gangwei and Zhou, Lijun and Chen, Long and Sun, Haiyang and Wang, Bing and Ma, Kun and Chen, Guang and Ye, Hangjun and Liu, Wenyu and Wang, Xinggang},
  booktitle = {ICLR},
  year={2026}
}

@inproceedings{zheng2026driveagentr1,
  title={DriveAgent-R1: Advancing VLM-based Autonomous Driving with Active Perception and Hybrid Thinking},
  author={Zheng, Weicheng and Mao, Xiaofei and Ye, Nanfei and Li, Pengxiang and Zhan, Kun and Lang, Xianpeng and Zhao, Hang},
  booktitle={ICLR},
  year={2026}
}

@article{bai2025qwen25vl,
  title={Qwen2.5-VL Technical Report},
  author={Bai, Shuai and Chen, Keqin and Liu, Xuejing and Wang, Jialin and Ge, Wenbin and Song, Sibo and Dang, Kai and Wang, Peng and Wang, Shijie and Tang, Jun and Zhong, Humen and Zhu, Yuanzhi and Yang, Mingkun and Li, Zhaohai and Wan, Jianqiang and Wang, Pengfei and Ding, Wei and Fu, Zheren and Xu, Yiheng and Ye, Jiabo and Zhang, Xi and Xie, Tianbao and Cheng, Zesen and Zhang, Hang and Yang, Zhibo and Xu, Haiyang and Lin, Junyang},
  journal={arXiv preprint arXiv:2502.13923},
  year={2025}
}

@inproceedings{qian2025agentthink,
  title={AgentThink: A Unified Framework for Tool-Augmented Chain-of-Thought Reasoning in Vision-Language Models for Autonomous Driving},
  author={Qian, Kangan and Jiang, Sicong and Zhong, Yang and Luo, Ziang and Huang, Zilin and Zhu, Tianze and Jiang, Kun and Yang, Mengmeng and Fu, Zheng and Miao, Jinyu and others},
  booktitle={EMNLP (Findings)},
  year={2025}
}

@inproceedings{nie2024reason2drive,
  title={Reason2drive: Towards interpretable and chain-based reasoning for autonomous driving},
  author={Nie, Ming and Peng, Renyuan and Wang, Chunwei and Cai, Xinyue and Han, Jianhua and Xu, Hang and Zhang, Li},
  booktitle={ECCV},
  year={2024},
}

@article{zhang2026vlgdrive,
  title={{VLG-Drive}: Unifying Vision-Language and Geometric Priors for Autonomous Driving},
  author={Zhang, Junge and Zhu, Jie and Jia, Yanqi and Xu, Xiangyu and Huang, Zixun and He, Wenbin and Li, Xin and Li, Jiachen and Ren, Liu},
  journal={arXiv preprint arXiv:2611.31952},
  year={2026}
}

@article{jiang2025alphadrive,
  title={Alphadrive: Unleashing the power of vlms in autonomous driving via reinforcement learning and reasoning},
  author={Jiang, Bo and Chen, Shaoyu and Zhang, Qian and Liu, Wenyu and Wang, Xinggang},
  journal={arXiv preprint arXiv:2503.07608},
  year={2025}
}

@inproceedings{li2026drive,
  title={Drive-r1: Bridging reasoning and planning in vlms for autonomous driving with reinforcement learning},
  author={Li, Yue and Tian, Meng and Zhu, Dechang and Zhu, Jiangtong and Lin, Zhenyu and Xiong, Zhiwei and Zhao, Xinhai},
  booktitle={AAAI},
  year={2026}
}

@inproceedings{gupta2023visprog,
  title={Visual Programming: Compositional Visual Reasoning without Training},
  author={Gupta, Tanmay and Kembhavi, Aniruddha},
  booktitle={IEEE/CVF Conference on Computer Vision and Pattern Recognition},
  year={2023}
}

@inproceedings{suris2023vipergpt,
  title={ViperGPT: Visual Inference via Python Execution for Reasoning},
  author={Sur{\'i}s, D{\'i}dac and Menon, Sachit and Vondrick, Carl},
  booktitle={IEEE/CVF International Conference on Computer Vision},
  year={2023}
}

@article{yang2023mmreact,
  title={MM-ReAct: Prompting ChatGPT for Multimodal Reasoning and Action},
  author={Yang, Zhengyuan and Li, Linjie and Wang, Jianfeng and Lin, Kevin and Azarnasab, Ehsan and Ahmed, Faisal and Liu, Zicheng and Liu, Ce and Zeng, Michael and Wang, Lijuan},
  journal={arXiv preprint arXiv:2303.11381},
  year={2023}
}

@inproceedings{zhu2026fusionagent,
  title={{FusionAgent}: A Multimodal Agent with Dynamic Model Selection for Human Recognition},
  author={Zhu, Jie and Guo, Xiao and Su, Yiyang and Jain, Anil and Liu, Xiaoming},
  booktitle={IEEE/CVF Conference on Computer Vision and Pattern Recognition},
  year={2026}
}

@inproceedings{mao2023agentdriver,
  title={A Language Agent for Autonomous Driving},
  author={Mao, Jiageng and Ye, Junjie and Qian, Yuxi and Pavone, Marco and Wang, Yue},
  booktitle={Conference on Language Modeling},
  year={2024}
}

@article{yang2025qwen3,
  title={Qwen3 Technical Report},
  author={Yang, An and others},
  journal={arXiv preprint arXiv:2505.09388},
  year={2025}
}

@article{cui2023drivellm,
  title={DriveLLM: Charting the path toward full autonomous driving with large language models},
  author={Cui, Yaodong and Huang, Shucheng and Zhong, Jiaming and Liu, Zhenan and Wang, Yutong and Sun, Chen and Li, Bai and Wang, Xiao and Khajepour, Amir},
  journal={IEEE Transactions on Intelligent Vehicles},
  volume={9},
  number={1},
  pages={1450--1464},
  year={2024}
}

@article{sha2023languagempc,
  title={LanguageMPC: Large language models as decision makers for autonomous driving},
  author={Sha, Hao and Mu, Yao and Jiang, Yuxuan and Chen, Li and Xu, Chenfeng and Luo, Ping and Li, Shengbo Eben and Tomizuka, Masayoshi and Zhan, Wei and Ding, Mingyu},
  journal={arXiv preprint arXiv:2310.03026},
  year={2023}
}

@inproceedings{mei2024leapad,
  title={Continuously Learning, Adapting, and Improving: A Dual-Process Approach to Autonomous Driving},
  author={Mei, Jianbiao and Ma, Yukai and Yang, Xuemeng and Wen, Licheng and Cai, Xinyu and Li, Xin and Fu, Daocheng and Zhang, Bo and Cai, Pinlong and Dou, Min and Shi, Botian and He, Liang and Liu, Yong and Qiao, Yu},
  booktitle={Advances in Neural Information Processing Systems},
  year={2024}
}

@inproceedings{choudhary2024talk2bev,
  title={Talk2BEV: Language-enhanced Bird's-eye View Maps for Autonomous Driving},
  author={Choudhary, Tushar and Dewangan, Vikrant and Chandhok, Shivam and Priyadarshan, Shubham and Jain, Anushka and Singh, Arun K. and Srivastava, Siddharth and Jatavallabhula, Krishna Murthy and Krishna, K. Madhava},
  booktitle={IEEE International Conference on Robotics and Automation},
  year={2024}
}

@inproceedings{tian2024token,
  title={Tokenize the World into Object-level Knowledge to Address Long-tail Events in Autonomous Driving},
  author={Tian, Ran and Li, Boyi and Weng, Xinshuo and Chen, Yuxiao and Schmerling, Edward and Wang, Yue and Ivanovic, Boris and Pavone, Marco},
  booktitle={Conference on Robot Learning},
  year={2024}
}

@inproceedings{schick2023toolformer,
  title={Toolformer: Language models can teach themselves to use tools},
  author={Schick, Timo and Dwivedi-Yu, Jane and Dess{\`\i}, Roberto and Raileanu, Roberta and Lomeli, Maria and Hambro, Eric and Zettlemoyer, Luke and Cancedda, Nicola and Scialom, Thomas},
  journal={Advances in neural information processing systems},
  year={2023}
}

@inproceedings{qin2024toolllm,
  title={ToolLLM: Facilitating Large Language Models to Master 16000+ Real-world APIs},
  author={Qin, Yujia and Liang, Shihao and Ye, Yining and Zhu, Kunlun and Yan, Lan and Lu, Yaxi and Lin, Yankai and Cong, Xin and Tang, Xiangru and Qian, Bill and Zhao, Sihan and Hong, Lauren and Tian, Runchu and Xie, Ruobing and Zhou, Jie and Gerstein, Mark and Li, Dahai and Liu, Zhiyuan and Sun, Maosong},
  booktitle={International Conference on Learning Representations},
  year={2024}
}

@inproceedings{shen2023hugginggpt,
  title={HuggingGPT: Solving AI Tasks with ChatGPT and its Friends in Hugging Face},
  author={Shen, Yongliang and Song, Kaitao and Tan, Xu and Li, Dongsheng and Lu, Weiming and Zhuang, Yueting},
  booktitle={Advances in Neural Information Processing Systems},
  year={2023}
}

@inproceedings{lu2023chameleon,
  title={Chameleon: Plug-and-Play Compositional Reasoning with Large Language Models},
  author={Lu, Pan and Peng, Baolin and Cheng, Hao and Galley, Michel and Chang, Kai-Wei and Wu, Ying Nian and Zhu, Song-Chun and Gao, Jianfeng},
  booktitle={Advances in Neural Information Processing Systems},
  year={2023}
}

@inproceedings{zhu2025qme,
  title={A Quality-Guided Mixture of Score-Fusion Experts Framework for Human Recognition},
  author={Zhu, Jie and Su, Yiyang and Kim, Minchul and Jain, Anil and Liu, Xiaoming},
  booktitle={IEEE/CVF International Conference on Computer Vision},
  year={2025}
}

@article{yang2023som,
  title={Set-of-Mark Prompting Unleashes Extraordinary Visual Grounding in GPT-4V},
  author={Yang, Jianwei and Zhang, Hao and Li, Feng and Zou, Xueyan and Li, Chunyuan and Gao, Jianfeng},
  journal={arXiv preprint arXiv:2310.11441},
  year={2023}
}

@inproceedings{wu2024vstar,
  title={V*: Guided Visual Search as a Core Mechanism in Multimodal LLMs},
  author={Wu, Penghao and Xie, Saining},
  booktitle={IEEE/CVF Conference on Computer Vision and Pattern Recognition},
  year={2024}
}

@inproceedings{hu2024sketchpad,
  title={Visual Sketchpad: Sketching as a Visual Chain of Thought for Multimodal Language Models},
  author={Hu, Yushi and Shi, Weijia and Fu, Xingyu and Roth, Dan and Ostendorf, Mari and Zettlemoyer, Luke and Smith, Noah A. and Krishna, Ranjay},
  booktitle={Advances in Neural Information Processing Systems},
  year={2024}
}

@inproceedings{ren2015fasterrcnn,
  title={Faster R-CNN: Towards Real-Time Object Detection with Region Proposal Networks},
  author={Ren, Shaoqing and He, Kaiming and Girshick, Ross and Sun, Jian},
  booktitle={Advances in Neural Information Processing Systems},
  year={2015}
}

@article{li2023toponet,
  title={Graph-based Topology Reasoning for Driving Scenes},
  author={Li, Tianyu and Chen, Li and Wang, Huijie and Li, Yang and Yang, Jiazhi and Geng, Xiangwei and Jiang, Shengyin and Wang, Yuting and Xu, Hang and Xu, Chunjing and Yan, Junchi and Luo, Ping and Li, Hongyang},
  journal={arXiv preprint arXiv:2304.05277},
  year={2023}
}

@article{huang2026wilddet3d,
  title={WildDet3D: Scaling Promptable 3D Detection in the Wild},
  author={Huang, Weikai and Zhang, Jieyu and Li, Sijun and Jia, Taoyang and Duan, Jiafei and Cheng, Yunqian and Cho, Jaemin and Wallingford, Matthew and Soraki, Rustin and Kim, Chris Dongjoo and Liu, Shuo and Clay, Donovan and Anderson, Taira and Han, Winson and Farhadi, Ali and Hariharan, Bharath and Ren, Zhongzheng and Krishna, Ranjay},
  journal={arXiv preprint arXiv:2604.08626},
  year={2026}
}

@inproceedings{zhang2026monocop,
  title={Unleashing the Power of Chain-of-Prediction for Monocular {3D} Object Detection},
  author={Zhang, Zhihao and Kumar, Abhinav and Ganesan, Girish Chandar and Liu, Xiaoming},
  booktitle={IEEE/CVF Conference on Computer Vision and Pattern Recognition},
  year={2026}
}

@article{chahe2025reasondrive,
  title={ReasonDrive: Efficient Visual Question Answering for Autonomous Vehicles with Reasoning-Enhanced Small Vision-Language Models},
  author={Chahe, Amirhosein and Zhou, Lifeng},
  journal={arXiv preprint arXiv:2504.10757},
  year={2025}
}

@inproceedings{cai2026src,
  title={Efficient Visual Question Answering Pipeline for Autonomous Driving via Scene Region Compression},
  author={Cai, Yuliang and Ye, Dongqiangzi and Chen, Zitian and Wu, Chongruo},
  booktitle={Proceedings of the IEEE/CVF Winter Conference on Applications of Computer Vision (WACV) Workshops},
  year={2026}
}

@article{mohamud2025hierarchical,
  title={Hierarchical Question-Answering for Driving Scene Understanding Using Vision-Language Models},
  author={Mohamud, Safaa Abdullahi Moallim and others},
  journal={arXiv preprint arXiv:2506.02615},
  year={2025}
}

@inproceedings{corbiere2026drivingvqa,
  title={{DrivingVQA}: A Dataset for Interleaved Visual Chain-of-Thought in Real-World Driving Scenarios},
  author={Corbi{\`e}re, Charles and Roburin, Simon and Montariol, Syrielle and Bosselut, Antoine and Alahi, Alexandre},
  booktitle={Findings of the Association for Computational Linguistics: EACL 2026},
  year={2026}
}

@inproceedings{ishihara2026strideqa,
  title={{STRIDE-QA}: Visual Question Answering Dataset for Spatiotemporal Reasoning in Urban Driving Scenes},
  author={Ishihara, Keishi and Sasaki, Kento and Takahashi, Tsubasa and Shiono, Daiki and Yamaguchi, Yu},
  booktitle={Proceedings of the AAAI Conference on Artificial Intelligence},
  year={2026}
}

@inproceedings{janjua2026p2,
  title={Don't Show Pixels, Show Cues: Unlocking Visual Tool Reasoning in Language Models via Perception Programs},
  author={Janjua, Muhammad Kamran and Silva, Hugo and Niu, Di and Rashidi, Bahador},
  booktitle={IEEE/CVF Conference on Computer Vision and Pattern Recognition},
  year={2026}
}

@inproceedings{mitra2024ccot,
  title={Compositional Chain-of-Thought Prompting for Large Multimodal Models},
  author={Mitra, Chancharik and Huang, Brandon and Darrell, Trevor and Herzig, Roei},
  booktitle={IEEE/CVF Conference on Computer Vision and Pattern Recognition},
  year={2024}
}

@article{tian2026kldrive,
  title={{KLDrive}: Fine-Grained {3D} Scene Reasoning for Autonomous Driving based on Knowledge Graph},
  author={Tian, Ye and Zhang, Jingyi and Wang, Zihao and Ren, Xiaoyuan and Yu, Xiaofan and Gungor, Onat and Rosing, Tajana},
  journal={arXiv preprint arXiv:2603.21029},
  year={2026}
}

@inproceedings{schafer2026egodyn,
  title={{EgoDyn-Bench}: Evaluating Ego-Motion Understanding in Vision-Centric Foundation Models for Autonomous Driving},
  author={Sch{\"a}fer, Finn Rasmus and Gao, Yuan and Wang, Dingrui and Stauner, Thomas and G{\"u}nnemann, Stephan and Piccinini, Mattia and Schmidt, Sebastian and Betz, Johannes},
  booktitle={European Conference on Computer Vision},
  year={2026}
}

@article{kukreja2026dissect,
  title={{DISSECT}: Diagnosing Where Vision Ends and Language Priors Begin in Scientific {VLMs}},
  author={Kukreja, Dikshant and Sah, Kshitij and Goyal, Karan and Mohania, Mukesh and Goyal, Vikram},
  journal={arXiv preprint arXiv:2604.06250},
  year={2026}
}

@inproceedings{endo2026downscaling,
  title={Downscaling Intelligence: Exploring Perception and Reasoning Bottlenecks in Small Multimodal Models},
  author={Endo, Mark and Yeung-Levy, Serena},
  booktitle={IEEE/CVF Conference on Computer Vision and Pattern Recognition},
  year={2026}
}

@inproceedings{zhu2026refine,
  title={Can Textual Reasoning Improve the Performance of {MLLMs} on Fine-grained Visual Classification?},
  author={Zhu, Jie and Su, Yiyang and Liu, Xiaoming},
  booktitle={Findings of the IEEE/CVF Conference on Computer Vision and Pattern Recognition},
  year={2026}
}
}

\end{document}